\documentclass{article}
\usepackage{microtype}
\usepackage{graphicx}
\usepackage{subcaption}
\usepackage{booktabs}
\usepackage{amsmath,amssymb}
\usepackage{array,tabularx,multirow}
\usepackage{longtable}
\usepackage{listings}
\usepackage[table]{xcolor}
\usepackage[hyperfootnotes=false]{hyperref}
\usepackage[preprint]{icml2026}
\usepackage[capitalize,noabbrev]{cleveref}
\crefrangeformat{appendix}{Appendices~#3#1#4--#5#2#6}
\newcommand{\Hbase}{H_{0}}

\newcommand{\missing}{\textemdash}

\definecolor{resultdiag}{gray}{0.48}
\definecolor{resultband}{gray}{0.94}
\newcommand{\resultmark}[1]{\makebox[0pt][l]{\kern0.1em\textsuperscript{\ensuremath{#1}}}}
\newcommand{\resultdash}{\textemdash}
\newcommand{\resultlegend}[1]{\textcolor{resultdiag}{#1} denotes a diagnostic test after failed Selection. $\dagger$ indicates reuse of $\Hbase$ results and $\ddagger$ native routing on every task.}
\newcommand{\resultnotesize}{\footnotesize\fontsize{8}{9.5}\selectfont}
\newsavebox{\resulttablemeasure}
\newlength{\resulttablewidth}

\newcolumntype{Y}{>{\raggedright\arraybackslash}X}

\icmltitlerunning{Evaluating Recursive Self-Improvement for Agent Token Efficiency}
\hypersetup{pdftitle={Evaluating Recursive Self-Improvement for Agent Token Efficiency},pdfauthor={}}
\begin{document}
\raggedbottom
\twocolumn[
\icmltitle{Evaluating Recursive Self-Improvement for Agent Token Efficiency}
\vskip -0.14in
\icmlsetsymbol{corr}{*}
\begin{icmlauthorlist}
  \icmlauthor{Junle Li}{zju}
  \icmlauthor{Weijian Deng}{thusz}
  \icmlauthor{Hehe Fan}{zju,corr}
\end{icmlauthorlist}
\icmlaffiliation{zju}{College of Artificial Intelligence, Zhejiang University, Hangzhou, China. Email: Junle Li \mbox{\textless{}junle.li@zju.edu.cn\textgreater{}}}
\icmlaffiliation{thusz}{SIGS, Tsinghua University \mbox{\textless{}dengwj16@sz.tsinghua.edu.cn\textgreater{}}}
\icmlcorrespondingauthor{Hehe Fan}{\mbox{hehefan@zju.edu.cn}}

\vskip 0.04in
{\centering\small
\textbf{Code:} \href{https://github.com/junle-li/RSI-Efficiency}{\texttt{github.com/junle-li/RSI-Efficiency}}\par}
\vskip 0.15in
]
\printAffiliationsAndNotice{\textsuperscript{*}Corresponding author. }
\begin{abstract}
\textcolor{black}{Improving agent token efficiency requires more than shortening responses, as total cost depends on how the agent executes its workflow. Can recursive self-improvement (RSI) reduce this whole-task cost while keeping quality close to baseline? We adapt five representative methods to revise agent harnesses with the model fixed and select low-cost revisions under a quality constraint. Across five representative benchmarks with independent repetitions, three of the 15 method--benchmark pairs with candidates tested in both runs used fewer tokens at equal or higher mean test quality. AFlow cut token use by 79.7\% on HotpotQA by sending fewer repeated demonstrations, while RRSI cut it by 22.7\% on ALFWorld by shortening checker responses. Call counts changed little in both cases. On HotpotQA, initial AFlow revisions missed the quality threshold in both runs. Subsequent revisions met it and cut token use further. The benefit of inheritance over direct edits at equal cost remains open.}
\end{abstract}

\section{Introduction}
\label{sec:introduction}

\begin{figure}[t]
\centering
\includegraphics[width=\columnwidth]{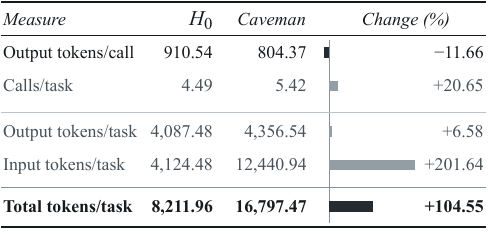}
\caption{\textbf{With Caveman, output fell by 11.66\% per call but rose by 6.58\% per task.} Across 274 \mbox{ALFWorld} test tasks (S01), the native harness $\Hbase$ made 1,230 calls and Caveman made 1,484. Bars show percentage changes relative to $\Hbase$.}
\label{fig:motivation}
\end{figure}

\textcolor{black}{Asking a language model agent to be brief can make it more expensive to run. On 274 ALFWorld test tasks in S01, Caveman's brevity instructions reduced output tokens per call by 11.66\%, yet the agent made more calls and used more than twice as many tokens per task. Its success rate also fell from 95.62\% to 93.80\% (\cref{fig:motivation}). An agent's execution cost depends on the full sequence of calls. Even when each reply is shorter, additional calls can repeat context and increase total token use. This matters when the same workflow is deployed repeatedly, because small costs at each step accumulate across tasks.}

\textcolor{black}{These costs depend in part on the agent harness, which determines what context the model receives, when it uses tools, and when it stops. This makes the harness a natural target for recursive self-improvement (RSI). Early feedback-based methods refined individual responses or guided subsequent attempts \citep{selfrefine,reflexion}. Later methods revise prompts, workflows, or agent code that can be reused across tasks \citep{dspy,adas,aflow,dgm,gepa,ace,rrsi}. A reusable revision can therefore change the cost of every subsequent execution. For example, a harness can keep retrieved evidence while sending fewer demonstrations on later calls. Several methods already account for cost \citep{sica,rrsi,harnessmm}, but a weighted objective can favor a higher-scoring harness even when it uses more tokens. This motivates a separate question: \emph{How much can RSI cut tokens per task at near-baseline quality?}}

\textcolor{black}{To study this question, we adapt GEPA-P, ACE, RRSI, AFlow, and HarnessMM to optimize different parts of the harness under a common quality constraint (\cref{sec:adaptations}). The task model stays fixed, and cost is measured by summing input and output tokens across all model calls in a task. Among revisions that meet the quality threshold and cost no more than the native harness on the selection split, the cheapest is chosen for held-out evaluation. This split tests whether savings observed during selection carry over to new tasks. The comparison covers IFBench, ALFWorld, HotpotQA, $\tau^2$-Bench, and AppWorld, using matched tasks and seeds, with $\Hbase$ and Caveman as controls (\cref{sec:protocol}).}

\textcolor{black}{Across the 15 method--benchmark pairs with candidates tested in both runs, three reduced mean token use while matching or exceeding mean baseline quality. The largest savings came from AFlow on HotpotQA (79.7\%) and RRSI on ALFWorld (22.7\%), with little change in call counts. AFlow sent fewer repeated demonstrations, while RRSI shortened checker responses (\cref{sec:results,app:lineages}). In both AFlow runs, later revisions met the quality threshold that first-generation candidates had missed. This recovery matters because a cheap revision has limited value if it falls below the required task quality. The value of inheritance relative to an equally costly search over direct edits remains open. The two cases also differ in how quickly the savings offset search and selection costs, from hundreds of additional tasks for AFlow to tens of thousands for RRSI.}

\section{Related Work}
\label{sec:related}

\paragraph{Targets of self-improvement.}
Self-Refine revises individual responses, and Reflexion carries feedback across trials \citep{selfrefine,reflexion}. STaR and Self-Instruct use generated data to update model weights \citep{star,selfinstruct}. STOP recursively revises its own scaffolding code with the model fixed \citep{stop}. We study harness edits that later revisions inherit and reuse across tasks.

\paragraph{Harness optimization.}
Search can target instructions \citep{ape,protegi,opro,gepa}, components of language-model programs \citep{dspy,mipro,textgrad}, or entire workflows and agents \citep{aflow,agentoptimizer,adas,dgm}. Reusable skills and experience \citep{voyager,expel,ace} cost input tokens each time they appear in a prompt. HarnessMM can avoid a model call when explicit guards permit reuse of a prior decision \citep{harnessmm}.

\paragraph{Costs over a trajectory.}
Prompt compression \citep{llmlingua,llmlingua2}, shorter reasoning \citep{chainofdraft}, and model routing \citep{frugalgpt,routellm} can reduce the cost of individual calls. Comparing observation masking with summarization, \citet{complexitytrap} found that longer trajectories can offset context savings. BATS accounts for token and tool costs under tool-call budgets \citep{bats}. We use Caveman \citep{caveman} as a fixed control for response brevity.

\paragraph{Cost-aware selection.}
Agent evaluation requires measuring both quality and cost \citep{agentsthatmatter}. SICA ranks agents by a weighted combination of performance, monetary cost, and elapsed time \citep{sica}. RRSI weighs quality against cost when selecting harness edits \citep{rrsi}. We minimize tokens per task subject to an empirical quality constraint and evaluate the selected policies on held-out tasks to limit selection bias \citep{cawley2010}.

\section{Evaluation Protocol}
\label{sec:protocol}

\subsection{Fixed model, variable harness}
Let $h$ denote a harness, $x$ a task, and $s$ an execution seed. We define harness-level RSI as an iterative process that uses execution feedback to revise an inherited harness. We include prompt and workflow optimizers as comparators. Each benchmark has a native baseline $\Hbase$ and an official per-task score $q(h,x;s)\in[0,1]$. We pair executions by task ID and seed within each benchmark, \textcolor{black}{with fixed model weights, scoring, tool permissions, and task limits.}

\begin{figure*}[t]
\centering
\includegraphics[width=0.97\textwidth]{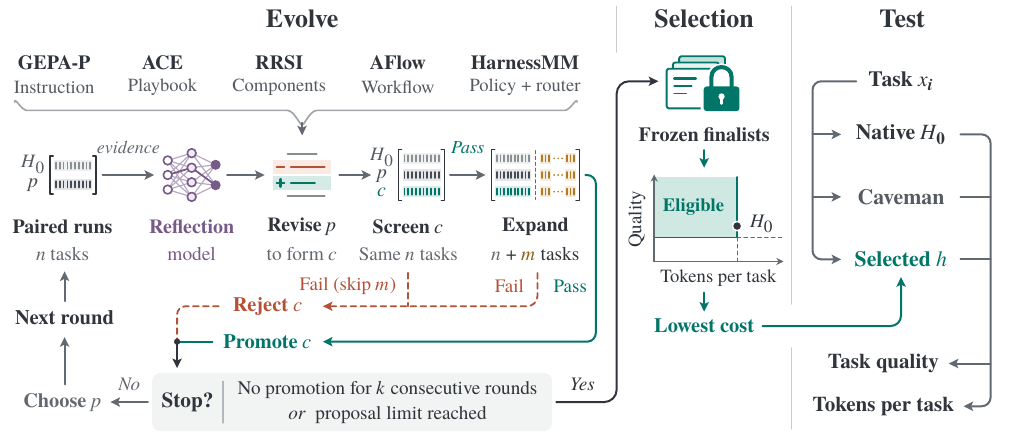}
\caption{\textbf{Paired harness evaluation.} Each search uses one method. Reflection and screening share $n=10$ tasks, and expansion adds $m$ more (gold). We set $k=6$ and consider up to 70 unique proposals per run. Relative to $\Hbase$, the shaded region permits at most a two-point drop in total score and no increase in mean tokens per task.}
\label{fig:protocol}
\end{figure*}

The experiment uses \texttt{qwen3.8-27b} with medium reasoning effort for task execution and \texttt{gpt-6.1-sol} with high effort for harness improvement. S01 uses search seed 11 and execution seed 101. S02 uses 22 and 102, respectively. The two runs are independent. Within a run the execution seed stays fixed across Evolve, Selection, and Test (\cref{fig:protocol}).

\begin{table*}[t]
\caption{\textcolor{black}{Benchmark setups and evaluation splits. The table lists the native harness and official quality metric for each benchmark. Each round uses $n$ tasks for proposals and initial screening and $m$ additional tasks for expanded evaluation.}}
\label{tab:benchmarks}
\centering\small
\begin{tabularx}{\textwidth}{@{}l Y l r r@{}}
\toprule
Domain & Task and native $\Hbase$ & Primary quality & Evolve / Selection / Test & $n/m$ \\
\midrule
IFB & IFBench (native response generation) & Strict prompt accuracy & 120 / 54 / 120 & 10 / 70 \\
ALF & ALFWorld (AdaPlanner) & Environment \texttt{won} & 512 / 128 / 274 & 10 / 90 \\
HQA & HotpotQA fullwiki (IRCoT chat-v2) & Answer EM & 500 / 100 / 1,000 & 10 / 90 \\
TAU & $\tau^2$-Bench (native text agent) & Official \texttt{reward\_basis} & 60 / 30 / 60 & 10 / 30 \\
APP & AppWorld (ReCoMa ReAct) & TestTracker task success & 90 / 57 / 585 & 10 / 50 \\
\bottomrule
\end{tabularx}
\end{table*}

\Cref{tab:benchmarks} lists the official metrics and task counts for all five benchmarks \citep{ifbench,alfworld,hotpotqa,tau2,appworld}. Their native harnesses include AdaPlanner, IRCoT, and ReAct-style execution \citep{adaplanner,ircot,react}. \Cref{tab:split-details} in \cref{app:splits} \textcolor{black}{lists the source splits.}

\subsection{Whole-trajectory token accounting}
\textcolor{black}{For a completed trajectory with $T$ calls, token cost is}
\begin{equation}
C(h,x;s)=\sum_{t=1}^{T}\bigl(P_t+O_t\bigr),
\label{eq:cost}
\end{equation}
where $P_t$ and $O_t$ are the recorded input and output tokens of call $t$. We count repeated instructions, demonstrations, retrieved history, and experience each time they enter a request. The cost includes action-bank generation and, on $\tau^2$-Bench, simulator and evaluator calls (\cref{tab:tau_roles} in \cref{app:components}). \textcolor{black}{We use reported counts as given.}

We report arithmetic means over tasks separately for each benchmark. We subtract mean baseline quality from mean candidate quality and express the difference in percentage points (pp). Relative savings equal one minus the ratio of mean candidate cost to mean $\Hbase$ cost. We include both successful and failed tasks in these averages. \textcolor{black}{We report search and selection costs separately.}

\subsection{Search, selection, and test}
In each round, we sample $n+m$ distinct tasks from Evolve. Tasks may be sampled again in subsequent rounds. All methods use the same sequence of batches for a given benchmark and seed. The first $n=10$ tasks inform candidate proposals and initial screening. \textcolor{black}{The other $m$ expand evaluation.}

Let $Q_B(h)=\sum_{x\in B}q(h,x;s)$ and let $\overline C_B(h)$ denote mean cost on batch $B$. At each stage, a candidate's total score on the batch may fall at most two points below that of the reference harness (\cref{tab:gates}). For binary outcomes, this means the candidate may solve up to two fewer tasks. This corresponds to a maximum drop of 20 pp on the initial screen and 2 to 5 pp on the combined batch. The quality reference changes from the parent on $n$ to $\Hbase$ on $n+m$. Both stages allow a candidate to cost up to 3\% more than its parent to encourage exploration.

\begin{table}[t]
\caption{\textcolor{black}{Quality and token-cost thresholds for accepting revisions and selecting finalists. Here $p$ is the parent harness and $c$ is the candidate revision. $Q$ is the sum of official task scores, and $\overline C$ is the mean token cost per task.}}
\label{tab:gates}
\centering\small
\begin{tabular}{@{}lll@{}}
\toprule
Stage & Quality floor & Cost ceiling \\
\midrule
$n$ & $Q(c)\geq Q(p)-2$ & $\overline C(c)\leq1.03\overline C(p)$ \\
$n+m$ & $Q(c)\geq Q(\Hbase)-2$ & $\overline C(c)\leq1.03\overline C(p)$ \\
Selection & $Q(c)\geq Q(\Hbase)-2$ & $\overline C(c)\leq\overline C(\Hbase)$ \\
\bottomrule
\end{tabular}
\end{table}

For each method--benchmark pair and seed, we analyze up to 70 unique proposals. Search stops early if six consecutive rounds yield no accepted candidate. The methods differ in how they count proposals (\cref{app:stopping}) and in calls per proposal. We set no common token budget.

We freeze finalists before evaluating them on the full Selection set. A finalist qualifies if it meets the quality floor and costs no more than $\Hbase$. We choose the cheapest qualifying policy, breaking ties by quality.

An empty finalist set leads to reuse of the paired $\Hbase$ test results. If finalists exist but none qualifies, we test one diagnostically. We choose the cheapest finalist that matches or exceeds baseline quality on Selection. If all score below baseline, we choose the highest-scoring finalist, breaking ties by cost. \Cref{tab:perseed} in \cref{app:per-seed} distinguishes these outcomes from a qualifying HarnessMM policy that routes every test task to native execution.

\section{Adapting Improvement Methods to Efficiency}
\label{sec:adaptations}

The five methods target different harness components across 20 method--benchmark pairs (\cref{tab:adaptations}). \Cref{app:adaptations} documents the changes to each method.

\begin{table*}[t]
\caption{\textcolor{black}{Harness components each method can revise and benchmarks on which it applies. All methods use the same task model. A dash indicates that a method is inapplicable to the benchmark.}}
\label{tab:adaptations}
\centering\small
\begin{tabularx}{\textwidth}{@{}l Y ccccc@{}}
\toprule
Method & Deployed object and principal adaptation & IFB & ALF & HQA & TAU & APP \\
\midrule
$\Hbase$ & Native harness with the shared model interface & $\checkmark$ & $\checkmark$ & $\checkmark$ & $\checkmark$ & $\checkmark$ \\
Caveman & Fixed brevity instructions counted at every eligible call & $\checkmark$ & $\checkmark$ & $\checkmark$ & $\checkmark$ & $\checkmark$ \\
GEPA-P & One instruction revised through reflection and frontier-based parent sampling & $\checkmark$ & $\checkmark$ & $\checkmark$ & $\checkmark$ & $\checkmark$ \\
ACE & Bounded playbook with a native Generator and paired tests of individual edits & $\checkmark$ & $\checkmark$ & $\checkmark$ & $\checkmark$ & $\checkmark$ \\
RRSI & Stage instructions and registered components revised by multiple roles & $\checkmark$ & $\checkmark$ & $\checkmark$ & $\checkmark$ & $\checkmark$ \\
AFlow & Workflow code with activation checks at native decision points & $\checkmark$ & -- & $\checkmark$ & -- & -- \\
HarnessMM & Action banks with a frozen router and deterministic guards on reuse & -- & $\checkmark$ & -- & $\checkmark$ & $\checkmark$ \\
\bottomrule
\end{tabularx}
\end{table*}

\paragraph{Instructions and experience.}
Caveman adds fixed brevity instructions to each eligible task-model call, leaving the native loop intact. GEPA-P uses GEPA's reflective proposals to revise a single short instruction. It samples parents in proportion to how often they attain the highest per-task score. \textcolor{black}{The score prioritizes quality and slightly favors lower costs.}

ACE uses the native harness as its Generator. It reflects on the resulting trajectories and proposes a single edit to a bounded playbook. Only edits that pass the paired evaluation carry forward. To limit repeated input, ACE selects a few entries at each eligible stage by lexical overlap.

\paragraph{Stage-specific edits.}
RRSI uses several roles to analyze trajectories, propose revisions, and critique them before evaluation. The original selection rule allows extra cost for sufficiently large quality gains. We require an explicit analysis of recurring costs and favor the cheapest variant that meets the common thresholds. We restrict changes to specified stages and local components. On ALFWorld, for example, RRSI can revise planning instructions, shorten notes in demonstrations, or supply local syntax checks to the native code checker (\cref{app:rrsi-alf-edits}).

\paragraph{Workflow edits.}
AFlow uses weighted sampling to choose a parent workflow and makes small edits to its code at native decision points. On IFBench it can revise the prompt along a single generation path. On HotpotQA it can select demonstrations and retrieved context, add paid review calls, or answer earlier. Promotion requires a change in execution on at least one of the $n$ screening tasks and positive net savings on $n+m$ under AFlow's attribution rule. \textcolor{black}{Test counts all calls.}

\paragraph{Decision reuse and routing.}
In HarnessMM, the task model records decisions in an action bank for later reuse. The controller replaces a model call only when exactly one action satisfies the guards in its decision graph. It records a certificate for each replacement and otherwise calls the native actor. We count the tokens spent generating the bank.

Search varies how the model generates the bank. A ridge-regression router predicts absolute token savings from public features to decide whether to request one. Each round, we fit it on Evolve, including the $n$ screening tasks but excluding the $m$ reserved for expansion. Grouped cross-fitting selects a threshold under the quality constraint. \textcolor{black}{We freeze the router before screening, Selection, and Test.}

\begin{table*}[t]
\caption{\textcolor{black}{Held-out task quality and mean token use across S01 and S02. $Q$ is the mean official task score (\%), and $C$ is the mean cost in thousands of tokens per task. \Cref{tab:perseed} reports results by run.}}
\label{tab:main}
\centering\small\setlength{\tabcolsep}{4pt}
\begin{tabular*}{\textwidth}{@{\extracolsep{\fill}}lrrrrrrrrrr@{\hspace{0.8em}}}
\toprule
& \multicolumn{2}{c}{IFB} & \multicolumn{2}{c}{ALF} & \multicolumn{2}{c}{HQA} & \multicolumn{2}{c}{TAU} & \multicolumn{2}{c}{APP} \\
\cmidrule(lr){2-3}\cmidrule(lr){4-5}\cmidrule(lr){6-7}\cmidrule(lr){8-9}\cmidrule(lr){10-11}
Method & $Q\uparrow$ (\%) & $C\downarrow$ (k) & $Q\uparrow$ (\%) & $C\downarrow$ (k) & $Q\uparrow$ (\%) & $C\downarrow$ (k) & $Q\uparrow$ (\%) & $C\downarrow$ (k) & $Q\uparrow$ (\%) & $C\downarrow$ (k) \\
\midrule
$\Hbase$ & $62.92$ & $4.91$ & $95.44$ & $8.30$ & $53.90$ & $30.22$ & $85.00$ & $137.65$ & $52.39$ & $214.35$ \\
\midrule[0.3pt]
Caveman & $56.25$ & $4.89$ & $93.80$ & $16.75$ & $54.70$ & $33.44$ & $85.00$ & $142.01$ & $48.97$ & $218.69$ \\
GEPA-P & $62.50$ & $4.69$ & $94.71$ & $7.50$ & $57.60$ & $31.01$ & $85.00$ & $135.61$ & \textcolor{resultdiag}{$50.94$} & \textcolor{resultdiag}{$205.05$\resultmark{\dagger}} \\
ACE & $61.25$ & $4.97$ & $94.89$ & $7.73$ & $57.70$ & $31.06$ & \textcolor{resultdiag}{$80.83$} & \textcolor{resultdiag}{$134.11$} & $52.39$ & $214.35$\resultmark{\dagger} \\
RRSI & \textcolor{resultdiag}{$59.58$} & \textcolor{resultdiag}{$5.27$} & $96.35$ & $6.42$ & $55.65$ & $28.18$\resultmark{\dagger} & $82.50$ & $129.58$ & \textcolor{resultdiag}{$47.18$} & \textcolor{resultdiag}{$196.80$\resultmark{\dagger}} \\
AFlow & $60.42$ & $4.06$ & \resultdash & \resultdash & $54.80$ & $6.13$ & \resultdash & \resultdash & \resultdash & \resultdash \\
HarnessMM & \resultdash & \resultdash & $94.89$ & $8.46$\resultmark{\ddagger} & \resultdash & \resultdash & $82.50$ & $132.29$\resultmark{\ddagger} & \textcolor{resultdiag}{$54.87$} & \textcolor{resultdiag}{$215.60$\resultmark{\dagger}} \\
\bottomrule
\addlinespace[3pt]
\end{tabular*}
\par\vspace{3pt}
{\resultnotesize\raggedright\resultlegend{Gray}\par
Gray text or a marker indicates that the status occurred in at least one run. A dash denotes an inapplicable pair.\par}
\end{table*}

\section{Results and Cost Analysis}
\label{sec:results}

\subsection{Overall results}
\begin{figure*}[!t]
\centering
\includegraphics[width=\textwidth]{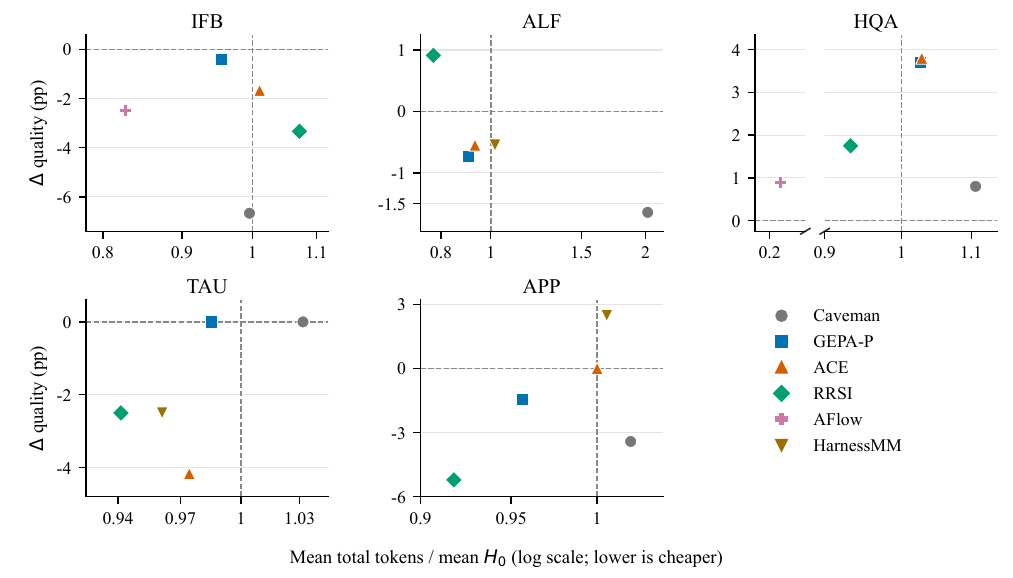}
\caption{\textbf{Task quality and token cost relative to the native harness.} Each of the 25 points compares equal-weight means over S01 and S02. The vertical axis shows $\bar Q-\bar Q_0$ in percentage points (pp) and the horizontal axis shows $\bar C/\bar C_0$, where subscript 0 denotes $\Hbase$. Points above and to the left of baseline parity indicate higher quality at lower cost. Logarithmic cost scales vary by benchmark, with a break for HQA. Means include diagnostic tests, inactive policies, and reused baseline results (\cref{tab:perseed}).}
\label{fig:tradeoff}
\end{figure*}

Three of the 15 method--benchmark pairs with candidates tested in both runs had lower mean token use and equal or higher mean test quality than $\Hbase$ (\cref{tab:main,fig:tradeoff}). AFlow saved 79.70\% on HotpotQA, RRSI saved 22.68\% on ALFWorld, and GEPA-P saved 1.48\% on $\tau^2$-Bench.

The full comparison includes all 40 searches (\cref{tab:perseed}). Of these, 29 produced a qualifying policy. We tested a finalist diagnostically in five runs where none qualified and reused paired $\Hbase$ results in six runs with no finalists.

We estimated 95\% intervals with a paired percentile bootstrap over task groups, keeping both seeds together in each of 2,000 replicates (\cref{tab:uncertainty} in \cref{app:uncertainty}). These intervals quantify task-sampling uncertainty conditional on the observed policies. Passing Selection does not establish statistical noninferiority on Test.

On HotpotQA, AFlow reduced mean cost from 30,218.02 to 6,133.66 tokens per task. Savings were 78.88\% in S01 and 80.53\% in S02, with a paired interval of $[79.22,80.17]\%$ for the two-seed estimate. Mean exact match rose from 53.90\% to 54.80\%. The changes were $-0.40$ and $+2.20$ pp, with an interval of $[-0.55,2.30]$ pp for the mean difference. GEPA-P and ACE achieved higher exact match (57.60\% and 57.70\%) at costs 2.62\% and 2.80\% above $\Hbase$, respectively.

On ALFWorld, RRSI reduced mean cost from 8,298.03 to 6,415.95 tokens per task. Savings reached 24.76\% in S01 and 20.64\% in S02, with a paired interval of $[18.12,27.10]\%$ for the two-seed estimate. Mean success rose from 95.44\% to 96.35\%. The changes were $+0.36$ pp in S01 and $+1.46$ pp in S02. As on HotpotQA, the interval for the mean quality difference included zero ($[-0.18,2.17]$ pp).

\begin{table*}[!t]
\caption{\textcolor{black}{Revision depth of selected policies and their held-out performance. Each run corresponds to one method, benchmark, and seed.}}
\label{tab:generations}
\centering\small
\renewcommand{\arraystretch}{1.12}
\setlength{\tabcolsep}{4pt}
\begin{tabular*}{\textwidth}{@{\extracolsep{\fill}}llrrr@{}}
\toprule
\multicolumn{2}{@{}l}{Selection} & & \multicolumn{2}{c@{}}{Test relative to $\Hbase$} \\
\cmidrule(r){1-2}\cmidrule(l){4-5}
Selected depth & First-generation finalists & Runs & Lower cost & Lower cost and $\bar Q \geq \bar Q_0$ \\
\midrule
$1$ & At least one qualified & 12 & 7 & 3 \\
$\geq 2$ & At least one qualified & 11 & 8 & 3 \\
$\geq 2$ & All exceeded the cost ceiling & 4 & 4 & 3 \\
$\geq 2$ & All fell below the quality floor & 2 & 2 & 1 \\
\midrule
\multicolumn{2}{@{}l}{All runs with a qualifying finalist} & 29 & 21 & 10 \\
\multicolumn{2}{@{}l}{No qualifying finalist at any depth} & 11 & \textemdash & \textemdash \\
\bottomrule
\end{tabular*}
\par\vspace{3pt}
{\resultnotesize\raggedright
Test columns count runs with lower mean cost per task. The last column also requires mean quality to match or exceed the baseline, with no tolerance. The first row includes three HarnessMM runs that used native execution throughout Test. Two had lower cost and one met both criteria. Dashes indicate that the counts exclude five diagnostic tests and six runs that reused baseline results.\par}
\end{table*}

\begin{figure}[!t]
\centering
\includegraphics[width=\columnwidth]{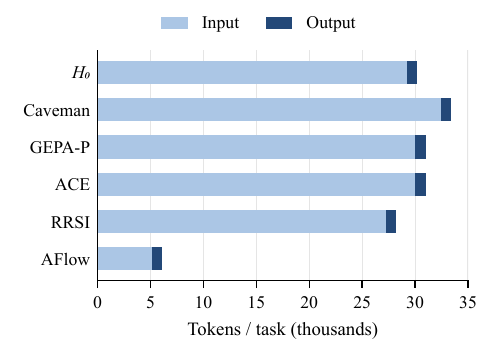}
\caption{\textbf{AFlow's HotpotQA savings are concentrated in input tokens.} Bars show mean input and output tokens per task across both S01 and S02. The RRSI mean includes the reused $\Hbase$ results for S01. \Cref{tab:hqa_decomposition} in \cref{app:components} reports \textcolor{black}{per-seed token counts and corresponding F1 scores.}}
\label{fig:hqa-components}
\end{figure}

On $\tau^2$-Bench, GEPA-P matched the baseline's mean quality of 85.00\%. The two runs differed sharply, with changes of $-6.67$ pp in S01 and $+6.67$ pp in S02. The interval for token savings also spanned zero, from $-6.64\%$ to $+9.58\%$.

\subsection{Sources of token savings}
\label{sec:decomposition}
On HotpotQA, AFlow reduced mean input from 29,227.79 to 5,146.30 tokens per task (\cref{fig:hqa-components}). This difference accounted for 99.99\% of net savings. Mean output changed little (990.23 to 987.37 tokens per task), as did call frequency (3.523 to 3.481 calls per task).

\begin{samepage}
Both selected workflows sent fewer demonstrations on repeated requests and retained all retrieved paragraphs. They \textcolor{black}{kept native stopping and added no review calls} (Please refer to \cref{app:aflow-edits}).
\par\end{samepage}

On ALFWorld, RRSI reduced mean output from 4,110.70 to 2,487.40 tokens per task, accounting for 86.25\% of net savings. Call frequency fell by 2.10\%. Both RRSI policies asked the native checker for a direct decision when a local syntax check passed. Only S02 had stage labels for both harnesses (\cref{fig:alf-components}). Each made one code-check call per task. Output per check fell from 1,213.12 to 84.47 tokens while initial planning cost rose.

On HotpotQA in S02, RRSI cut calls by 13.54\% and tokens by 13.55\% as exact match rose by 3.50~pp. Its instructions emphasized focused queries and stopping once evidence sufficed (\cref{app:rrsi-edits,app:cases}). S01 produced no finalist.

\subsection{How quality and cost changed across generations}
Of the 29 searches with a qualifying finalist, 17 selected a policy at depth two or greater (\cref{tab:generations}). We classified all 269 finalists post hoc by the number of inherited revisions from $\Hbase$ or AFlow's native workflow (\cref{app:lineages}). A direct revision of the starting harness has depth one, even when proposed late in search. Seven of the 12 selected first-generation policies \textcolor{black}{appeared after round one.}

In 11 of the 17 searches that selected a later generation, at least one first-generation finalist already qualified. We compared the selected policy with the cheapest qualifying first-generation finalist across all branches of the same search. Relative to that finalist, the median reduction in mean Selection cost was 8.14\% across runs (range 0.23--17.00\%). Expanding the candidate pool can only lower or preserve the minimum qualifying cost on Selection. Only the selected policy reached Test, so the corresponding cost difference on new tasks remains unknown.

In the remaining six searches, restricting Selection to first-generation finalists would have left no qualifying policy. All first-generation finalists exceeded the cost ceiling in four runs and missed the quality floor in two. All six selected policies used fewer tokens than $\Hbase$ on Test, and four matched or exceeded baseline quality. The two exceptions were AFlow on HotpotQA in S01 ($-0.40$~pp) and IFBench in S02 ($-3.33$~pp). These comparisons use individual runs, whereas \cref{tab:main} averages both seeds.

\begin{table*}[t]
\caption{\textcolor{black}{HarnessMM controls on the Evolve split for isolating action-bank generation and guarded callback reuse.}}
\label{tab:ablation}
\centering\small
\setlength{\tabcolsep}{9pt}
\renewcommand{\arraystretch}{1.10}
\begin{tabular*}{\textwidth}{@{\extracolsep{\fill}}lcrrrrrrrr@{}}
\toprule
& & & \multicolumn{2}{c}{Native ($\Hbase$)} & \multicolumn{2}{c}{Authorship only} & \multicolumn{3}{c@{}}{Reuse enabled} \\
\cmidrule(lr){4-5}\cmidrule(lr){6-7}\cmidrule(l){8-10}
Benchmark & Seed & $N$ & $Q\uparrow$ (\%) & $C\downarrow$ (k) & $Q\uparrow$ (\%) & $C\downarrow$ (k) & $Q\uparrow$ (\%) & $C\downarrow$ (k) & Cert. \\
\midrule
\multirow{2}{*}{ALFWorld} & S01 & $131$ & $91.60$ & $8.29$ & $93.13$ & $8.56$ & $90.84$ & $8.57$ & $0$ \\
 & S02 & $100$ & $90.00$ & $9.27$ & $90.00$ & $9.27$ & $91.00$ & $9.33$ & $0$ \\
\addlinespace[3pt]
\multirow{2}{*}{$\tau^2$-Bench} & S01 & $58$ & $87.93$ & $160.25$ & $58.62$ & $93.52$ & $51.72$ & $82.49$ & $3$ \\
 & S02 & $60$ & $86.67$ & $157.09$ & $41.67$ & $80.49$ & $55.00$ & $99.61$ & $3$ \\
\addlinespace[3pt]
\multirow{2}{*}{AppWorld} & S01 & $43$ & $65.12$ & $123.78$ & $60.47$ & $112.53$ & $69.77$ & $112.85$ & $0$ \\
 & S02 & $57$ & $68.42$ & $117.01$ & $64.91$ & $126.00$ & $66.67$ & $101.09$ & $0$ \\
\bottomrule
\end{tabular*}
\par\vspace{3pt}
{\resultnotesize\raggedright
Each row compares all three arms on the same $N$ distinct tasks. Both HarnessMM variants generate action banks under a fixed policy.\par
\textit{Authorship only} retains native callbacks. \textit{Reuse enabled} permits guarded substitutions. \textit{Cert.} counts certified callback substitutions.\par
$Q$ is mean task quality. $C$ is the mean cost per task in thousands of tokens, including the cost of generating action banks.\par}
\end{table*}

On HotpotQA, every first-generation AFlow finalist fell below the quality floor (\cref{tab:hqa-lineage}). The first revisions in the selected lineages cost less than $\Hbase$ but lost 5~pp (S01) and 3~pp (S02) in exact match, beyond the 2~pp allowed. In both lineages the second generation qualified and the third reduced token cost even further. In S02, the last two revisions both scored 2~pp above baseline \textcolor{black}{as the relative cost fell (0.217 to 0.172).}

On ALFWorld, RRSI selected policies at depths 24 and 26 despite already having qualifying first-generation alternatives (\cref{app:rrsi-alf-edits}). Individual revisions sometimes traded token cost for task quality. In S01, the round-54 parent solved three fewer Selection tasks than $\Hbase$ ($-2.34$~pp). The round-57 child qualified by narrowing the deficit to the allowed two tasks ($-1.56$~pp), even though its cost ratio rose from 0.719 to 0.720.

\subsection{Quality losses and inactive policies}
Several methods saved tokens at the expense of task quality. On IFBench, AFlow saved 17.32\% while strict prompt accuracy fell by 2.50 pp. On ALFWorld, GEPA-P and ACE saved 9.62\% and 6.83\%, with success rates down 0.73 and 0.55 pp, respectively.

\paragraph{Costs on jointly solved tasks.}
An agent can lower its average cost by spending fewer tokens on failures. We therefore recomputed savings on Test tasks that both the selected policy and $\Hbase$ solved, restricting both mean costs to the same tasks (\cref{app:distributions}). On HotpotQA, AFlow saved 80.20\% on 500 such tasks in S01 and 81.65\% on 499 in S02. On ALFWorld, RRSI saved 27.57\% on 260 tasks in S01 and 21.09\% on 259 in S02.

The diagnostic RRSI policy on AppWorld in S01 saved only 5.56\% on the 214 jointly solved tasks. Across all 585 tasks, it saved 15.97\% while quality fell by 10.43~pp. The 230 tasks that both policies failed contributed 13.05 percentage points of the overall savings. \textcolor{black}{S02 had no finalist.}

Conditioning on joint success excludes tasks on which the outcome changed. For example, AFlow answered 54 HotpotQA questions in S02 that $\Hbase$ missed, but missed 32 that $\Hbase$ answered correctly. The net gain of 2.20~pp thus reflected changes on 86 questions. We use joint successes to locate savings and retain all tasks in the primary comparison.

\begin{samepage}
Excluding the most expensive tenth of baseline tasks reduced RRSI's AppWorld savings to 4.87\%. The same trimming left AFlow's HotpotQA savings near 79\% and 81\%. On ALFWorld, RRSI reduced median and 95th-percentile costs in both runs, although the maximum increased.
\par\end{samepage}

\paragraph{Recurring costs and policy activation.}
Input accounted for 96.87\% of Caveman's extra tokens on ALFWorld in S01 (\cref{fig:motivation}). The increase of 8,316.46 input tokens per task reflects both the repeated brevity instructions and changes to plans, repairs, and interaction histories.

Three HarnessMM policies passed Selection but routed every test task to native execution, one on ALFWorld (S01) and both on $\tau^2$-Bench (\cref{tab:activation} in \cref{app:components}). Differences from the archived baseline reflect separate native executions. In the second ALFWorld run, HarnessMM generated empty banks for all 274 tasks. It replaced no callbacks and used 0.51\% more tokens than $\Hbase$.

In the diagnostic AppWorld run (S02), HarnessMM routed 386 of 585 tasks to bank generation. Eight banks contained actions and six callbacks were replaced. Mean task cost rose by 1.19\%. S01 reused the baseline results.

In the fixed-policy controls on Evolve (\cref{tab:ablation}), HarnessMM replaced no callbacks on ALFWorld or AppWorld. On $\tau^2$-Bench, the reuse arm made three substitutions per seed and cost less than $\Hbase$, but quality fell from 87.93\% to 51.72\% in S01 and from 86.67\% to 55.00\% in S02.

\subsection{Amortizing search costs}
We estimated how many additional tasks would offset search and selection costs by dividing these costs by the mean tokens saved per task (\cref{fig:amortization,tab:searchcost}). On HotpotQA, AFlow spent 20.09 million tokens in S01 and 22.20 million in S02, saving 23,904 and 24,265 tokens per task, respectively. On ALFWorld, RRSI spent 161.75 million and 151.36 million \textcolor{black}{tokens, or 2,034 and 1,731 saved per task.}

The higher upfront cost and smaller absolute saving per task together imply a roughly 95-fold difference in the number of tasks needed to break even. AFlow would break even after 841 and 915 additional tasks, compared with 79,542 and 87,461 for RRSI. At 10,000 additional tasks, AFlow would save about 220 million tokens net in each run. RRSI would still cost 134--141 million tokens more than native execution. These projections compare two method--benchmark pairs and assume that the observed mean savings persist. We count both models' tokens equally and exclude baseline archive construction and final testing (\cref{app:search-accounting}).

Search continued after AFlow nominated the selected HotpotQA workflows in rounds 7 and 8. Subsequent rounds consumed 39.4\% and 41.6\% of Evolve evaluation tokens, respectively (\cref{app:search-figures}). Because Selection scores became available only after search, these fractions do not establish how much an online stopping rule could save.

\section{Discussion and Limitations}
\label{sec:discussion}

\paragraph{Where tokens accumulate.}
The two largest savings at comparable mean quality came from shortening inputs or outputs at specific stages. As evidence accumulated on HotpotQA, the native harness sent the same demonstrations with every request. AFlow retained all retrieved paragraphs while sending fewer demonstrations. On ALFWorld, the planner still had to produce executable code. Once a local syntax check passed, however, RRSI asked the checker to return just its decision.

A general instruction to be brief adds input tokens each time it appears. In the first ALFWorld run, Caveman shortened responses on average, yet the agent made enough additional calls to increase total output.

HarnessMM spends tokens generating an action bank even when it replaces no callbacks. When it does replace a callback, replaying the native call from the same state could estimate the immediate savings. Subsequent actions and costs could still differ.

\paragraph{What later revisions contributed.}
In both selected AFlow lineages on HotpotQA, the second generation met the quality threshold that the first had missed. The third then reduced cost further. In both ALFWorld runs, RRSI already had qualifying first-generation alternatives. Later revisions lowered the best qualifying cost on Selection, but only the selected policies reached Test.

A search restricted to direct edits could have spent the same tokens exploring more alternatives. To isolate the value of inheritance, we would compare two searches with equal token budgets, the same permitted edits, and access to execution feedback. The first could revise earlier candidates, while the second would always edit the starting harness. We would apply the same selection rule and evaluate both policies on matched Test tasks.

\paragraph{Quality on new tasks.}
Allowing a two-point deficit on Selection permits a larger drop in mean quality on smaller sets, from 1.56~pp on ALFWorld to 6.67~pp on $\tau^2$-Bench. For deployment, the acceptable drop should reflect the consequences of failure and be set before search.

Search revisits Evolve tasks, and choosing among many finalists on a finite Selection set can introduce selection bias \citep{cawley2010}. Some qualifying policies lost quality or cost more on Test. \textcolor{black}{Differences across splits may reflect overfitting or sampling variation.}

\paragraph{Scope and limitations.}
The token breakdown locates savings within a trajectory, but several edits may contribute to the same change. For example, isolating the effect of fewer demonstrations in AFlow's S01 HotpotQA workflow would require holding the final formatting instruction fixed (\cref{tab:pending-ablations} in \cref{app:attribution}).

Methods shared a native baseline within each benchmark but differed in benchmark coverage, permitted edits, prompt placement, and auxiliary controls. The number of model calls and task evaluations per proposal also varied. With one task model and two search seeds, our comparisons apply to the adaptations and runs studied here. Token counts do not measure latency, energy use, cache-adjusted prices, or computation by deterministic tools.

\section{Conclusion}
\label{sec:conclusion}

\textcolor{black}{This study examines whether recursive self-improvement can lower the token cost of an agent's full execution while keeping task quality close to baseline. The largest savings come from changing how existing calls are used: AFlow reduces the context resent on HotpotQA, and RRSI shortens checker responses on ALFWorld. These cases show that the harness can substantially affect token use even when the model and call frequency change little. Successive revisions help AFlow meet the quality threshold in both runs, leaving open whether inheritance offers an advantage over direct edits under the same search budget. The practical value of these savings depends on how often the revised harness is reused and whether the savings offset the cost of finding it.}
\section*{Impact Statement}
AFlow improved the HotpotQA exact match rate in S02 but lost credit on 32 questions for which the native answer matched the reference. A change in wording alone can affect this score (\cref{app:cases}). \textcolor{black}{Reviewing these cases before deployment can separate harmless wording changes from errors users must correct.}
\begingroup
\urlstyle{same}
\frenchspacing
\bibliography{references}
\bibliographystyle{icml2026}
\endgroup
\clearpage
\appendix
\onecolumn
\input{sections/appendix_contents}
\section{Experimental Protocol}
\label{app:protocol}

We release the implementations of all method adaptations, experiment configurations, and fixed task splits, together with instructions for reproducing the experiments.

\subsection{Data coverage and measurement}
We collected the results on December 11, 2026. The 30 method--benchmark pairs each used two seeds, giving 20 static control runs and 40 searches. The 60 results comprise 20,543 directly executed test episodes and 3,925 entries reused from matched baseline runs. We excluded preliminary validation runs and duplicate backups.

We verified task IDs and execution seeds against the fixed task lists. We recomputed mean quality and cost from per-task results using the recorded official scores, checked call counts, and verified that input and output tokens summed to each task's cost. Earlier failed attempts are excluded from the cost of the final trajectory. The S01 HotpotQA and $\tau^2$-Bench baselines provide per-task component totals and call counts but lack complete records of individual calls. The S01 ALFWorld baseline includes input and output counts for each call but lacks the labels needed to assign costs to stages.

\subsection{Task lists and native dataset splits}
\label{app:splits}
Within each benchmark, Evolve, Selection, and Test are disjoint in both task IDs and group IDs (\cref{tab:split-details}). Within an Evolve round, we sample by task ID, so related tasks may appear on both sides of the $n/m$ split. We weight test tasks equally.

\begin{table}[htbp]
\caption{Task counts by partition and original dataset split. Parentheses give the number of distinct groups in each task list. The Test column refers to the held-out tasks used in this study.}
\label{tab:split-details}
\centering\small
\begin{tabular}{@{}lrrrp{3.1in}@{}}
\toprule
Domain & Evolve & Selection & Test & Original source splits \\
\midrule
IFB & 120 (120) & 54 (54) & 120 (120) & All three partitions use the official pool. \\
ALF & 512 (317) & 128 (64) & 274 (184) & Evolve and Selection use train. Test uses valid\_seen and valid\_unseen. \\
HQA & 500 (457) & 100 (100) & 1,000 (1,000) & Evolve and Selection use train. Test uses validation. \\
TAU & 60 (44) & 30 (29) & 60 (47) & Text-v1-en task collection. \\
APP & 90 (30) & 57 (19) & 585 (195) & Train, dev, and combined test\_normal/test\_challenge, respectively. \\
\bottomrule
\end{tabular}
\end{table}

\subsection{Native harnesses}
For each benchmark, $\Hbase$ implements the native execution procedure through a shared model interface. The following implementation choices apply to all methods on that benchmark.

\paragraph{IFBench.}
The native response generator produces one answer, which is checked by the official strict prompt-level evaluator. Decoding and seed settings are fixed, and the full user instruction is retained.

\paragraph{ALFWorld.}
The baseline preserves AdaPlanner's planning, code checking, plan execution, feedback repair, and checkpoints. State updates follow confirmed environment actions. Repair prompts include the previous plan and the most recent three steps of feedback. Restart-step queries occur only when another repair round remains. At the 50-action boundary, the harness checks for success before ending the episode.

\paragraph{HotpotQA.}
We retain IRCoT's participant graph, sentence-by-sentence retrieval and reasoning, exit control, and answer extraction. Chat-v2 uses separate instructions for intermediate reasoning and final answering in place of forwarding the original newline stop rule to the reasoning model. Retrieval uses local SQLite FTS5 BM25 with top-$k=6$, a 4,000-character paragraph limit, at most 15 accumulated paragraphs, and at most ten accepted reasoning sentences.

\paragraph{$\tau^2$-Bench.}
The native text agent, simulator, business tools, and official \texttt{reward\_basis} remain in use. Costs include all model roles. Any regrading after a scoring failure uses the original dialogue.

\paragraph{AppWorld.}
We retain ReCoMa ReAct execution, Python/API actions, application state, native history trimming, and TestTracker scoring. The study's execution limits replace the original monetary stopping criterion.

\subsection{Decoding, gates, and stopping}
\label{app:stopping}
\begin{table}[htbp]
\caption{Decoding and execution settings. The last two columns express the allowance of two total score points as a change in mean quality (pp). Output limits apply per call and time limits per episode.}
\label{tab:settings}
\centering\small
\begin{tabular}{@{}lrrrrr@{}}
\toprule
Domain & Temperature & Output cap & Episode limit (s) & $n+m$ tolerance (pp) & Selection tolerance (pp) \\
\midrule
IFB & 0.6 & 32,768 & 1,900 & 2.50 & 3.70 \\
ALF & 0 & 16,384 & 14,400 & 2.00 & 1.56 \\
HQA & 0 & 16,384 & 7,200 & 2.00 & 2.00 \\
TAU & 0 & 16,384 & 14,400 & 5.00 & 6.67 \\
APP & 0 & 16,384 & 21,600 & 3.33 & 3.51 \\
\bottomrule
\end{tabular}
\end{table}

All common thresholds in \cref{tab:gates} are inclusive. \Cref{tab:settings} expresses the quality tolerances in percentage points for each benchmark. We apply the limit of 70 unique proposals separately to each method--benchmark pair and seed. Search stops early after six consecutive rounds without an accepted candidate. Each acceptance resets this count to zero.

The model names in \cref{sec:protocol} follow the experimental configuration. Output limits per improvement request are 9,216 tokens for GEPA-P and ACE, 20,000 for RRSI, and 32,768 for AFlow and HarnessMM.

GEPA-P counts complete instructions as proposals and ACE counts complete edited playbooks. RRSI counts distinct versions on first submission to the Critic, including revisions. AFlow counts semantically distinct graphs that pass static checks. HarnessMM counts normalized policies admitted to fitting, with no extra slot for the routing threshold.

On ALFWorld, RRSI made 70 unique proposals in 63 rounds in S01 and 68 in 56 rounds in S02 (\cref{tab:searchcost}).

\subsection{Search cost accounting}
\label{app:search-accounting}
We based Selection, the search plots, and the candidate index on nominations from the first 70 unique proposals of each run. In one run, we applied the limit retrospectively before Selection.

Selection uses each run's paired baseline measurements. Test uses a shared baseline archive for each benchmark and execution seed.

The main analysis counts tokens spent proposing candidates and evaluating them on Evolve and Selection. Across the 15 runs in \cref{tab:additional-costs}, superseded attempts and work beyond the proposal limit accounted for an additional 16.700 million tokens. We report these costs separately and retain the original elapsed search times.

\begin{table}[!htbp]
\centering
\begin{minipage}{0.82\linewidth}
\captionsetup{justification=raggedright,singlelinecheck=false}
\caption{\textcolor{black}{Search budgets before and after the protocol change.}}
\label{tab:additional-costs}
\centering\small
\renewcommand{\arraystretch}{0.98}
\setlength{\tabcolsep}{9pt}
\setlength{\aboverulesep}{1.5pt}\setlength{\belowrulesep}{2pt}
\begin{tabular*}{\linewidth}{@{\extracolsep{\fill}}llrrrr@{}}
\toprule
& & & \multicolumn{2}{c}{Additional cost} & \\
\cmidrule(lr){4-5}
Run & Benchmark & Main analysis & Improver & Evaluation & Recorded total \\
\midrule
GEPA-P (S02) & IFB & $3.599$ & $0.000$ & $0.025$ & $3.624$ \\
 & ALF & $117.874$ & $0.224$ & $7.629$ & $125.728$ \\
 & HQA & $65.334$ & $0.000$ & $0.169$ & $65.503$ \\
 & TAU & $88.017$ & $0.000$ & $0.968$ & $88.985$ \\
 & APP & $17.035$ & $0.000$ & $0.000$ & $17.035$ \\
\addlinespace[3pt]
RRSI (S01) & IFB & $7.362$ & $0.000$ & $0.038$ & $7.400$ \\
 & ALF & $161.754$ & $0.105$ & $0.613$ & $162.473$ \\
 & HQA & $15.418$ & $0.000$ & $0.366$ & $15.784$ \\
 & TAU & $49.296$ & $0.000$ & $2.743$ & $52.039$ \\
 & APP & $40.692$ & $0.000$ & $2.349$ & $43.041$ \\
\addlinespace[3pt]
RRSI (S02) & IFB & $11.159$ & $0.000$ & $0.020$ & $11.179$ \\
 & ALF & $151.358$ & $0.000$ & $0.127$ & $151.484$ \\
 & HQA & $67.712$ & $0.000$ & $0.051$ & $67.763$ \\
 & TAU & $251.422$ & $0.000$ & $1.270$ & $252.692$ \\
 & APP & $30.596$ & $0.000$ & $0.000$ & $30.596$ \\
\bottomrule
\end{tabular*}
\par\vspace{3pt}
{\resultnotesize\raggedright
Additional costs cover superseded attempts and work beyond the proposal limit.\par
The recorded total combines the cost in the main analysis with both additional costs before rounding.\par
}
\end{minipage}
\end{table}

\section{Detailed Adaptation Analysis}
\label{app:adaptations}

\subsection{Caveman brevity instructions}
Caveman asks for concise responses that preserve technical facts, code, and qualifications. We include the same brevity instructions in the system message for IFBench generation, all ALFWorld stages, HotpotQA reasoning and final answering, $\tau^2$-Bench agent responses, and AppWorld code generation. Simulator and evaluator prompts remain unchanged.

\subsection{Instruction search and parent selection in GEPA-P}
GEPA-P starts from $\Hbase$ with an empty instruction. We retain GEPA's reflection and parent sampling but disable component cycling and candidate merging. To revise the shared instruction, the model receives paired parent and baseline results, token breakdowns, public trajectories, and feedback on recent edits. It also reviews successful trajectories with high token costs.

For parent selection, a completed execution with zero quality scores $-1$. For $q>0$, the score is
\begin{equation}
s(q,C)=q\left[1+\frac{0.01}{1+C/\max(1,C_{\Hbase})}\right].
\label{eq:gepa-score}
\end{equation}
GEPA removes dominated candidates and credits all ties for the highest per-task score. It uses only measured scores and skips tasks where $\Hbase$ has no competitor. The common thresholds in \cref{tab:gates} govern child acceptance.

GEPA-P requests one short English instruction, preferably one sentence under 45 words. \Cref{tab:injection} gives the enforced byte limits and the stages at which GEPA-P and ACE can insert text.

\begin{table}[htbp]
\caption{Eligible stages and prompt limits. Byte counts cover only the GEPA-P instruction or the ACE entries inserted per call.}
\label{tab:injection}
\centering\small
\begin{tabular}{@{}llrr@{}}
\toprule Domain & Eligible stages & Body budget (UTF-8 bytes) & ACE maximum entries/call \\
\midrule
IFB & generation & 800 & 2 \\
ALF & initial\_plan, feedback\_repair & 800 & 2 \\
HQA & reasoning & 1,200 & 3 \\
TAU & agent\_response & 800 & 2 \\
APP & code & 1,600 & 3 \\
\bottomrule
\end{tabular}
\end{table}

\subsection{Playbook edits in ACE}
The original ACE implementation supports batched updates and can regenerate answers after reflection and again after a playbook update \citep{ace}. In our adaptation, the Reflector reviews each of the $n$ native trajectories separately. We rerun the tasks from scratch to evaluate the Curator's proposed revision. \textcolor{black}{On Test, the Generator uses the frozen playbook.}

The Curator can add a group of entries, delete or replace one entry, or abstain. The playbook holds at most 24 entries of up to 360 UTF-8 bytes each. ACE ranks entries by word overlap with the stage and recent visible user text, then inserts the top entries that fit (\cref{tab:injection}). Ranking requires no embedding search or model calls. Injection counts, explicit references, and the Reflector's assessments of benefit or harm inform offline edits only.

\subsection{Cost-guided component edits in RRSI}
In RRSI, quality gains above the noise threshold can justify higher costs. Within the noise band, the original rule weighs quality, relative cost, and structural novelty \citep{rrsi}. We retain the four roles but advance only the cheapest variant that meets the common thresholds (\cref{tab:gates}).

The Analyst can assign up to three Digester tasks per round, reserving the first for mandatory cost analysis. The Analyst and each Digester can make up to six calls. The Proposer drafts two variants independently from the same parent before evaluating either. Each variant allows up to 12 Proposer calls, one revision of up to six calls, and up to three Critic calls per review. Proposals identify the affected stages or mechanisms and proposal tasks, predict changes in input, output, and call counts, and flag quality risks. \textcolor{black}{The Critic checks the predicted costs against permitted edits and observed trajectories.}

RRSI edits bounded instructions at specific stages. IFBench retains the full prompt and one generation. Other benchmarks also allow selective skill injection, local functions on public state, and memory that resets between episodes. These components cannot access arbitrary files, networks, or additional models.

On ALFWorld, RRSI can shorten demonstration comments without changing the program. A local helper can supply syntax evidence without executing the plan or bypassing the native checker (\cref{app:rrsi-alf-edits}). On HotpotQA, edits cannot change the retrieval graph or rewrite the question, retrieved paragraphs, or previously accepted reasoning steps. On $\tau^2$-Bench, business rules, tool schemas, simulator, and scorer remain fixed. On AppWorld, RRSI can abbreviate exact duplicates of earlier API documentation exchanges while retaining the originals and current feedback.

Fixed limits replace the cosine schedule. IFBench and ALFWorld allow up to four edits per variant for 24 rounds, three for the next 13, then two. The first two stages last 48 and 25 rounds on the other benchmarks. After three rounds without acceptance, the second variant can explore an untested component. Pruning also requires a proposal and evaluation. We evaluate each variant's edits jointly.

\subsection{AFlow workflows at native decision points}
The original AFlow implementation supplies the HotpotQA context directly and scores answer F1 \citep{aflow}. For fullwiki, we run the graph inside IRCoT's retrieval loop and use exact match (EM) as the primary metric. Our local implementation retains small graph edits and mixes uniform and softmax sampling over leading parent candidates, favoring lower cost once they meet the quality floor.

The graph uses the stage and public state to choose the next native request. IFBench allows conditional prompts but requires the full instruction and one terminal generation. HotpotQA allows the graph to select and order demonstrations and paragraphs, request up to two paid reviews per native decision, or finalize after a specified reasoning step is accepted. Retrieval, tools, and scoring remain native. Edits span one to five lines in graph and prompt files and must use permitted operators. Changes to comments or whitespace alone do not count.

For promotion, we estimate net savings by comparing graph decisions at public states with recorded requests. We charge for added reviews and exclude output-length differences for identical primary requests. \textcolor{black}{Test counts all trajectory tokens.}

\subsection{Guarded callback reuse and routing in HarnessMM}
We retain HarnessMM's executable decision graphs, guards, and substitution certificates \citep{harnessmm}. If the guards identify no unique action, control returns directly to the native actor. The improvement model chooses bank settings. The task model writes the bank, and we count tokens for its instructions, schema, root actions, and candidate actions.

Substitution preserves the underlying action. On ALFWorld, a bank attached to an accepted plan can answer an existing in-plan query only if the preceding observation supports the exact answer. It cannot add queries or skip actions. On $\tau^2$-Bench, the agent can specify read-only steps in advance for execution after a tool result. Confirmations, writes, ambiguity, and changes in user state require native reasoning. On AppWorld, the model returns a full code response and possible later actions. The native extractor and application session process each later block.

Search varies bank size (1--16), the maximum number of consecutive fast steps (1--8), generation focus (three options), detail (compact or explicit), topology (chain or exclusive branch), and eligible stages. Each round starts with three fixed controls on $n$ tasks ($\Hbase$, authorship-only, and enabled). We then propose a policy and fit the router on Evolve excluding the current $m$ tasks, leaving 422 tasks on ALFWorld, 30 on $\tau^2$-Bench, and 40 on AppWorld.

We fit a ridge regression to predict absolute token savings. Using pooled out-of-fold predictions from grouped two-fold cross-fitting, we select one threshold that reduces total tokens at a loss of at most two total score points. We refit on the full fitting set and freeze the router before screening. The $n$ screening tasks inform both the proposal and the router fit. Cross-fitting leaves this overlap intact, so screening is not an independent evaluation. The router and bank policy remain fixed for Selection and Test.

The router uses only public inputs. On $\tau^2$-Bench, routing depends largely on the public policy and domain identifier. The simulator's private request remains hidden. Categories need support from two or more independent training groups. Unsupported tasks and those below threshold use $\Hbase$, with all fallback calls counted.

\clearpage
\section{Detailed Results and Cost Analysis}
\label{app:results}

\subsection{Results by seed and deployment status}
\label{app:per-seed}
\begingroup\small\setlength{\tabcolsep}{9pt}
\sbox{\resulttablemeasure}{\begin{tabular}{@{}lcrrrrl@{\hspace{0.8em}}}
Method & Seed & $Q\uparrow$ (\%) & $C\downarrow$ (k) & $\Delta Q$ (pp) & Saving (\%) & Status \\
HarnessMM & S01 & $63.33$ & $142.28$ & $-13.33$ & $-104.55$ & No finalist \\
\end{tabular}}
\setlength{\resulttablewidth}{\wd\resulttablemeasure}
\setlength{\LTcapwidth}{\resulttablewidth}
\begin{longtable}[c]{@{}lcrrrrl@{\hspace{0.8em}}}
\caption{Test results by method, benchmark, and seed. $C$ is mean cost in thousands of tokens per task.}\label{tab:perseed}\\
\toprule
Method & Seed & $Q\uparrow$ (\%) & $C\downarrow$ (k) & $\Delta Q$ (pp) & Saving (\%) & Status \\
\midrule\endfirsthead
\multicolumn{7}{@{}l@{}}{\begin{NoHyper}\textcolor{black}{\textit{Table~\arabic{table}.} (continued)}\end{NoHyper}} \\[3pt]
\toprule
Method & Seed & $Q\uparrow$ (\%) & $C\downarrow$ (k) & $\Delta Q$ (pp) & Saving (\%) & Status \\
\midrule\endhead
\bottomrule
\addlinespace[3pt]
\multicolumn{7}{@{}p{\resulttablewidth}@{}}{\resultnotesize\raggedright\resultlegend{Diag}} \\
\multicolumn{7}{@{}p{\resulttablewidth}@{}}{\resultnotesize\raggedright Base denotes $\Hbase$, Static the fixed control, and Pass a qualifying policy.} \\
\multicolumn{7}{@{}p{\resulttablewidth}@{}}{\resultnotesize\raggedright No finalist indicates baseline reuse. $\Delta Q=Q_{\mathrm{method}}-Q_{\Hbase}$ in percentage points.} \\
\multicolumn{7}{@{}p{\resulttablewidth}@{}}{\resultnotesize\raggedright Savings compare mean task costs. A dash marks baseline differences.} \\
\endfoot
\bottomrule
\addlinespace[3pt]
\multicolumn{7}{@{}p{\resulttablewidth}@{}}{\resultnotesize\raggedright\resultlegend{Diag}} \\
\multicolumn{7}{@{}p{\resulttablewidth}@{}}{\resultnotesize\raggedright Base denotes $\Hbase$, Static the fixed control, and Pass a qualifying policy.} \\
\multicolumn{7}{@{}p{\resulttablewidth}@{}}{\resultnotesize\raggedright No finalist indicates baseline reuse. $\Delta Q=Q_{\mathrm{method}}-Q_{\Hbase}$ in percentage points.} \\
\multicolumn{7}{@{}p{\resulttablewidth}@{}}{\resultnotesize\raggedright Savings compare mean task costs. A dash marks baseline differences.} \\
\endlastfoot
\rowcolor{resultband}[0pt][0pt]
\multicolumn{7}{@{}l@{}}{\strut\hspace{4pt}\textbf{IFB}\quad($N=120$)} \\*
$\Hbase$ & S01 & $63.33$ & $4.63$ & \resultdash & \resultdash & Base \\*
 & S02 & $62.50$ & $5.20$ & \resultdash & \resultdash & Base \\
\addlinespace[2pt]
Caveman & S01 & $55.00$ & $4.72$ & $-8.33$ & $-1.90$ & Static \\*
 & S02 & $57.50$ & $5.07$ & $-5.00$ & $+2.54$ & Static \\
\addlinespace[2pt]
GEPA-P & S01 & $62.50$ & $4.79$ & $-0.83$ & $-3.40$ & Pass \\*
 & S02 & $62.50$ & $4.60$ & $+0.00$ & $+11.65$ & Pass \\
\addlinespace[2pt]
ACE & S01 & $60.00$ & $4.94$ & $-3.33$ & $-6.65$ & Pass \\*
 & S02 & $62.50$ & $5.00$ & $+0.00$ & $+3.90$ & Pass \\
\addlinespace[2pt]
RRSI & \textcolor{resultdiag}{S01} & \textcolor{resultdiag}{$57.50$} & \textcolor{resultdiag}{$5.63$} & \textcolor{resultdiag}{$-5.83$} & \textcolor{resultdiag}{$-21.73$} & \textcolor{resultdiag}{Diag} \\*
 & S02 & $61.67$ & $4.91$ & $-0.83$ & $+5.63$ & Pass \\
\addlinespace[2pt]
AFlow & S01 & $61.67$ & $3.61$ & $-1.67$ & $+21.93$ & Pass \\*
 & S02 & $59.17$ & $4.51$ & $-3.33$ & $+13.23$ & Pass \\
\addlinespace[4pt]
\rowcolor{resultband}[0pt][0pt]
\multicolumn{7}{@{}l@{}}{\strut\hspace{4pt}\textbf{ALF}\quad($N=274$)} \\*
$\Hbase$ & S01 & $95.62$ & $8.21$ & \resultdash & \resultdash & Base \\*
 & S02 & $95.26$ & $8.38$ & \resultdash & \resultdash & Base \\
\addlinespace[2pt]
Caveman & S01 & $93.80$ & $16.80$ & $-1.82$ & $-104.55$ & Static \\*
 & S02 & $93.80$ & $16.69$ & $-1.46$ & $-99.12$ & Static \\
\addlinespace[2pt]
GEPA-P & S01 & $94.89$ & $7.38$ & $-0.73$ & $+10.19$ & Pass \\*
 & S02 & $94.53$ & $7.62$ & $-0.73$ & $+9.07$ & Pass \\
\addlinespace[2pt]
ACE & S01 & $94.53$ & $7.86$ & $-1.09$ & $+4.28$ & Pass \\*
 & S02 & $95.26$ & $7.60$ & $+0.00$ & $+9.32$ & Pass \\
\addlinespace[2pt]
RRSI & S01 & $95.99$ & $6.18$ & $+0.36$ & $+24.76$ & Pass \\*
 & S02 & $96.72$ & $6.65$ & $+1.46$ & $+20.64$ & Pass \\
\addlinespace[2pt]
HarnessMM & S01 & $94.89$ & $8.48$ & $-0.73$ & $-3.30$ & Pass\resultmark{\ddagger} \\*
 & S02 & $94.89$ & $8.43$ & $-0.36$ & $-0.51$ & Pass \\
\addlinespace[4pt]
\rowcolor{resultband}[0pt][0pt]
\multicolumn{7}{@{}l@{}}{\strut\hspace{4pt}\textbf{HQA}\quad($N=1{,}000$)} \\*
$\Hbase$ & S01 & $54.70$ & $30.30$ & \resultdash & \resultdash & Base \\*
 & S02 & $53.10$ & $30.13$ & \resultdash & \resultdash & Base \\
\addlinespace[2pt]
Caveman & S01 & $54.50$ & $33.41$ & $-0.20$ & $-10.26$ & Static \\*
 & S02 & $54.90$ & $33.47$ & $+1.80$ & $-11.06$ & Static \\
\addlinespace[2pt]
GEPA-P & S01 & $57.80$ & $30.75$ & $+3.10$ & $-1.47$ & Pass \\*
 & S02 & $57.40$ & $31.27$ & $+4.30$ & $-3.78$ & Pass \\
\addlinespace[2pt]
ACE & S01 & $57.60$ & $30.83$ & $+2.90$ & $-1.75$ & Pass \\*
 & S02 & $57.80$ & $31.29$ & $+4.70$ & $-3.86$ & Pass \\
\addlinespace[2pt]
RRSI & S01 & $54.70$ & $30.30$ & $+0.00$ & $+0.00$ & No finalist\resultmark{\dagger} \\*
 & S02 & $56.60$ & $26.05$ & $+3.50$ & $+13.55$ & Pass \\
\addlinespace[2pt]
AFlow & S01 & $54.30$ & $6.40$ & $-0.40$ & $+78.88$ & Pass \\*
 & S02 & $55.30$ & $5.87$ & $+2.20$ & $+80.53$ & Pass \\
\newpage
\rowcolor{resultband}[0pt][0pt]
\multicolumn{7}{@{}l@{}}{\strut\hspace{4pt}\textbf{TAU}\quad($N=60$)} \\*
$\Hbase$ & S01 & $88.33$ & $142.28$ & \resultdash & \resultdash & Base \\*
 & S02 & $81.67$ & $133.02$ & \resultdash & \resultdash & Base \\
\addlinespace[2pt]
Caveman & S01 & $86.67$ & $146.91$ & $-1.67$ & $-3.26$ & Static \\*
 & S02 & $83.33$ & $137.11$ & $+1.67$ & $-3.08$ & Static \\
\addlinespace[2pt]
GEPA-P & S01 & $81.67$ & $140.46$ & $-6.67$ & $+1.28$ & Pass \\*
 & S02 & $88.33$ & $130.76$ & $+6.67$ & $+1.70$ & Pass \\
\addlinespace[2pt]
ACE & S01 & $75.00$ & $131.33$ & $-13.33$ & $+7.69$ & Pass \\*
 & \textcolor{resultdiag}{S02} & \textcolor{resultdiag}{$86.67$} & \textcolor{resultdiag}{$136.90$} & \textcolor{resultdiag}{$+5.00$} & \textcolor{resultdiag}{$-2.92$} & \textcolor{resultdiag}{Diag} \\
\addlinespace[2pt]
RRSI & S01 & $75.00$ & $128.07$ & $-13.33$ & $+9.98$ & Pass \\*
 & S02 & $90.00$ & $131.08$ & $+8.33$ & $+1.46$ & Pass \\
\addlinespace[2pt]
HarnessMM & S01 & $80.00$ & $134.69$ & $-8.33$ & $+5.33$ & Pass\resultmark{\ddagger} \\*
 & S02 & $85.00$ & $129.89$ & $+3.33$ & $+2.35$ & Pass\resultmark{\ddagger} \\
\addlinespace[4pt]
\rowcolor{resultband}[0pt][0pt]
\multicolumn{7}{@{}l@{}}{\strut\hspace{4pt}\textbf{APP}\quad($N=585$)} \\*
$\Hbase$ & S01 & $53.85$ & $219.82$ & \resultdash & \resultdash & Base \\*
 & S02 & $50.94$ & $208.89$ & \resultdash & \resultdash & Base \\
\addlinespace[2pt]
Caveman & S01 & $51.11$ & $214.89$ & $-2.74$ & $+2.24$ & Static \\*
 & S02 & $46.84$ & $222.48$ & $-4.10$ & $-6.51$ & Static \\
\addlinespace[2pt]
GEPA-P & \textcolor{resultdiag}{S01} & \textcolor{resultdiag}{$50.94$} & \textcolor{resultdiag}{$201.22$} & \textcolor{resultdiag}{$-2.91$} & \textcolor{resultdiag}{$+8.46$} & \textcolor{resultdiag}{Diag} \\*
 & S02 & $50.94$ & $208.89$ & $+0.00$ & $+0.00$ & No finalist\resultmark{\dagger} \\
\addlinespace[2pt]
ACE & S01 & $53.85$ & $219.82$ & $+0.00$ & $+0.00$ & No finalist\resultmark{\dagger} \\*
 & S02 & $50.94$ & $208.89$ & $+0.00$ & $+0.00$ & No finalist\resultmark{\dagger} \\
\addlinespace[2pt]
RRSI & \textcolor{resultdiag}{S01} & \textcolor{resultdiag}{$43.42$} & \textcolor{resultdiag}{$184.70$} & \textcolor{resultdiag}{$-10.43$} & \textcolor{resultdiag}{$+15.97$} & \textcolor{resultdiag}{Diag} \\*
 & S02 & $50.94$ & $208.89$ & $+0.00$ & $+0.00$ & No finalist\resultmark{\dagger} \\
\addlinespace[2pt]
HarnessMM & S01 & $53.85$ & $219.82$ & $+0.00$ & $+0.00$ & No finalist\resultmark{\dagger} \\*
 & \textcolor{resultdiag}{S02} & \textcolor{resultdiag}{$55.90$} & \textcolor{resultdiag}{$211.38$} & \textcolor{resultdiag}{$+4.96$} & \textcolor{resultdiag}{$-1.19$} & \textcolor{resultdiag}{Diag} \\
\end{longtable}
\endgroup

\clearpage
\subsection{Paired uncertainty}
\label{app:uncertainty}
We draw task groups with replacement within each benchmark, preserving all tasks in each group, the pairing with $\Hbase$, and both observed seeds. For each replicate, we recompute the mean quality difference and the ratio of mean costs. We use bootstrap seed 20261210 and report the 2.5th and 97.5th percentiles. These descriptive intervals condition on the observed searches and are unadjusted for adaptive selection or multiple comparisons. Reusing a baseline result gives a paired difference of zero by construction.
\begin{table}[!htbp]
\centering
\begin{minipage}{0.90\linewidth}
\caption{Paired estimates of quality change and token savings relative to the native harness, with 95\% bootstrap confidence intervals from 2,000 replicates.}
\label{tab:uncertainty}
\centering\small
\renewcommand{\arraystretch}{1.16}
\setlength{\tabcolsep}{20pt}
\begin{tabularx}{\linewidth}{@{}l>{\raggedleft\arraybackslash}Xr@{\,}r>{\raggedleft\arraybackslash}Xr@{\,}r@{}}
\toprule
& \multicolumn{3}{c}{Quality change (pp)} & \multicolumn{3}{c@{}}{Token saving (\%)} \\
\cmidrule(lr){2-4}\cmidrule(l){5-7}
Method & Estimate & \multicolumn{2}{c}{95\% CI} & Estimate & \multicolumn{2}{c@{}}{95\% CI} \\
\midrule
\rowcolor{resultband}[0pt][0pt]
\multicolumn{7}{@{}l@{}}{\strut\hspace{4pt}\textbf{IFBench}\quad(120 task groups)} \\
Caveman & $-6.67$ & $[-12.93,$ & $-0.42]$ & $+0.45$ & $[-11.85,$ & $10.88]$ \\
GEPA-P & $-0.42$ & $[-5.42,$ & $4.59]$ & $+4.56$ & $[-6.77,$ & $14.55]$ \\
ACE & $-1.67$ & $[-7.50,$ & $4.58]$ & $-1.07$ & $[-12.27,$ & $9.01]$ \\
RRSI & \textcolor{resultdiag}{$-3.33$} & \textcolor{resultdiag}{$[-9.58,$} & \textcolor{resultdiag}{$2.50]$} & \textcolor{resultdiag}{$-7.25$} & \textcolor{resultdiag}{$[-18.34,$} & \textcolor{resultdiag}{$2.90]$} \\
AFlow & $-2.50$ & $[-9.17,$ & $4.17]$ & $+17.32$ & $[8.40,$ & $25.61]$ \\
\addlinespace[4pt]
\rowcolor{resultband}[0pt][0pt]
\multicolumn{7}{@{}l@{}}{\strut\hspace{4pt}\textbf{ALFWorld}\quad(184 task groups)} \\
Caveman & $-1.64$ & $[-3.31,$ & $0.00]$ & $-101.81$ & $[-116.08,$ & $-88.68]$ \\
GEPA-P & $-0.73$ & $[-1.81,$ & $0.36]$ & $+9.62$ & $[6.28,$ & $12.28]$ \\
ACE & $-0.55$ & $[-1.95,$ & $0.56]$ & $+6.83$ & $[3.57,$ & $9.84]$ \\
RRSI & $+0.91$ & $[-0.18,$ & $2.17]$ & $+22.68$ & $[18.12,$ & $27.10]$ \\
HarnessMM\resultmark{\ddagger} & $-0.55$ & $[-1.57,$ & $0.36]$ & $-1.89$ & $[-4.61,$ & $0.77]$ \\
\addlinespace[4pt]
\rowcolor{resultband}[0pt][0pt]
\multicolumn{7}{@{}l@{}}{\strut\hspace{4pt}\textbf{HotpotQA}\quad(1,000 task groups)} \\
Caveman & $+0.80$ & $[-0.60,$ & $2.30]$ & $-10.66$ & $[-12.75,$ & $-8.54]$ \\
GEPA-P & $+3.70$ & $[2.00,$ & $5.45]$ & $-2.62$ & $[-6.66,$ & $1.37]$ \\
ACE & $+3.80$ & $[2.15,$ & $5.55]$ & $-2.80$ & $[-6.56,$ & $1.26]$ \\
RRSI\resultmark{\dagger} & $+1.75$ & $[0.80,$ & $2.70]$ & $+6.75$ & $[5.18,$ & $8.33]$ \\
AFlow & $+0.90$ & $[-0.55,$ & $2.30]$ & $+79.70$ & $[79.22,$ & $80.17]$ \\
\addlinespace[4pt]
\rowcolor{resultband}[0pt][0pt]
\multicolumn{7}{@{}l@{}}{\strut\hspace{4pt}\textbf{$\tau^2$-Bench}\quad(47 task groups)} \\
Caveman & $+0.00$ & $[-5.74,$ & $6.25]$ & $-3.17$ & $[-10.07,$ & $3.82]$ \\
GEPA-P & $+0.00$ & $[-6.45,$ & $6.78]$ & $+1.48$ & $[-6.64,$ & $9.58]$ \\
ACE & \textcolor{resultdiag}{$-4.17$} & \textcolor{resultdiag}{$[-12.50,$} & \textcolor{resultdiag}{$3.28]$} & \textcolor{resultdiag}{$+2.57$} & \textcolor{resultdiag}{$[-3.68,$} & \textcolor{resultdiag}{$9.01]$} \\
RRSI & $-2.50$ & $[-10.34,$ & $5.00]$ & $+5.86$ & $[-1.84,$ & $13.29]$ \\
HarnessMM\resultmark{\ddagger} & $-2.50$ & $[-10.66,$ & $6.14]$ & $+3.89$ & $[-4.25,$ & $12.51]$ \\
\addlinespace[4pt]
\rowcolor{resultband}[0pt][0pt]
\multicolumn{7}{@{}l@{}}{\strut\hspace{4pt}\textbf{AppWorld}\quad(195 task groups)} \\
Caveman & $-3.42$ & $[-7.18,$ & $0.51]$ & $-2.02$ & $[-7.83,$ & $3.88]$ \\
GEPA-P\resultmark{\dagger} & \textcolor{resultdiag}{$-1.45$} & \textcolor{resultdiag}{$[-3.25,$} & \textcolor{resultdiag}{$0.34]$} & \textcolor{resultdiag}{$+4.34$} & \textcolor{resultdiag}{$[1.50,$} & \textcolor{resultdiag}{$7.23]$} \\
ACE\resultmark{\dagger} & $+0.00$ & $[0.00,$ & $0.00]$ & $+0.00$ & $[0.00,$ & $0.00]$ \\
RRSI\resultmark{\dagger} & \textcolor{resultdiag}{$-5.21$} & \textcolor{resultdiag}{$[-7.35,$} & \textcolor{resultdiag}{$-3.08]$} & \textcolor{resultdiag}{$+8.19$} & \textcolor{resultdiag}{$[5.18,$} & \textcolor{resultdiag}{$11.10]$} \\
HarnessMM\resultmark{\dagger} & \textcolor{resultdiag}{$+2.48$} & \textcolor{resultdiag}{$[0.60,$} & \textcolor{resultdiag}{$4.36]$} & \textcolor{resultdiag}{$-0.58$} & \textcolor{resultdiag}{$[-3.42,$} & \textcolor{resultdiag}{$2.04]$} \\
\bottomrule
\end{tabularx}
\par\vspace{4pt}
{\resultnotesize\raggedright
Quality changes are in percentage points (pp). Positive savings indicate fewer tokens per task.\par
\resultlegend{Gray text}\par
As in \cref{tab:main}, each indicator applies if at least one seed has the stated outcome.\par}
\end{minipage}
\end{table}

\clearpage

\subsection{Cost components and activation}
\label{app:components}
\begin{table}[!htbp]
\centering
\begin{minipage}{0.90\linewidth}
\captionsetup{justification=raggedright,singlelinecheck=false}
\caption{Answer quality and whole-trajectory token costs on HotpotQA.}
\label{tab:hqa_decomposition}
\centering\small
\renewcommand{\arraystretch}{1.10}
\setlength{\tabcolsep}{12pt}
\begin{tabular*}{\linewidth}{@{\extracolsep{\fill}}lcrrrrrr@{}}
\toprule
& & \multicolumn{2}{c}{Answer quality (\%)} & & \multicolumn{3}{c@{}}{Tokens per task (k)} \\
\cmidrule(lr){3-4}\cmidrule(l){6-8}
Method & Seed & EM & F1 & Calls/task & Input & Output & Total \\
\midrule
\multirow{2}{*}{$\Hbase$} & S01 & $54.70$ & $67.98$ & $3.531$ & $29.305$ & $0.998$ & $30.303$ \\
 & S02 & $53.10$ & $66.70$ & $3.515$ & $29.150$ & $0.982$ & $30.133$ \\
\addlinespace[2pt]
\multirow{2}{*}{Caveman} & S01 & $54.50$ & $68.21$ & $3.445$ & $32.445$ & $0.968$ & $33.412$ \\
 & S02 & $54.90$ & $68.43$ & $3.448$ & $32.483$ & $0.982$ & $33.465$ \\
\midrule[0.3pt]
\multirow{2}{*}{GEPA-P} & S01 & $57.80$ & $71.83$ & $3.556$ & $29.670$ & $1.079$ & $30.748$ \\
 & S02 & $57.40$ & $70.56$ & $3.626$ & $30.255$ & $1.017$ & $31.272$ \\
\addlinespace[2pt]
\multirow{2}{*}{ACE} & S01 & $57.60$ & $71.22$ & $3.556$ & $29.759$ & $1.075$ & $30.834$ \\
 & S02 & $57.80$ & $71.38$ & $3.609$ & $30.193$ & $1.102$ & $31.294$ \\
\addlinespace[2pt]
\multirow{2}{*}{RRSI} & S01\resultmark{\dagger} & $54.70$ & $67.98$ & $3.531$ & $29.305$ & $0.998$ & $30.303$ \\
 & S02 & $56.60$ & $69.96$ & $3.039$ & $25.231$ & $0.819$ & $26.050$ \\
\addlinespace[2pt]
\multirow{2}{*}{AFlow} & S01 & $54.30$ & $68.23$ & $3.531$ & $\mathbf{5.395}$ & $1.004$ & $\mathbf{6.399}$ \\
 & S02 & $55.30$ & $69.52$ & $3.430$ & $\mathbf{4.898}$ & $0.970$ & $\mathbf{5.868}$ \\
\bottomrule
\end{tabular*}
\par\vspace{3pt}
{\resultnotesize\raggedright
EM is the primary score and F1 the auxiliary score. Bold marks the lowest input and total token counts for each seed.\par
The S01 baseline uses archived per-task totals. $\dagger$ indicates reuse of the corresponding $\Hbase$ results.\par
}
\end{minipage}
\end{table}

\begin{table}[!htbp]
\centering
\begin{minipage}{0.90\linewidth}
\captionsetup{justification=raggedright,singlelinecheck=false}
\caption{Mean token cost per task by model role on $\tau^2$-Bench, in thousands of tokens.}
\label{tab:tau_roles}
\centering\small
\renewcommand{\arraystretch}{1.17}
\setlength{\tabcolsep}{6pt}
\begin{tabular*}{\linewidth}{@{\extracolsep{\fill}}lrrr!{\hspace{2pt}}r!{\hspace{8pt}}rrr!{\hspace{2pt}}r@{}}
\toprule
& \multicolumn{4}{c}{S01} & \multicolumn{4}{c@{}}{S02} \\
\cmidrule(lr){2-5}\cmidrule(l){6-9}
Method & Agent & Simulator & Evaluator & Total & Agent & Simulator & Evaluator & Total \\
\midrule
$\Hbase$ & $100.082$ & $41.597$ & $0.597$ & $142.276$ & $95.875$ & $36.561$ & $0.579$ & $133.015$ \\
Caveman & $109.491$ & $36.879$ & $0.536$ & $146.907$ & $100.776$ & $35.788$ & $0.549$ & $137.113$ \\
\midrule[0.3pt]
GEPA-P & $98.578$ & $41.313$ & $0.566$ & $140.457$ & $94.749$ & $35.404$ & $0.603$ & $130.757$ \\
ACE & $93.422$ & $37.322$ & $0.584$ & $131.328$ & \textcolor{resultdiag}{$96.187$} & \textcolor{resultdiag}{$40.152$} & \textcolor{resultdiag}{$0.558$} & \textcolor{resultdiag}{$136.896$} \\
RRSI & $93.479$ & $34.032$ & $0.560$ & $128.071$ & $95.774$ & $34.696$ & $0.610$ & $131.080$ \\
HarnessMM\resultmark{\ddagger} & $95.858$ & $38.313$ & $0.515$ & $134.687$ & $93.023$ & $36.272$ & $0.597$ & $129.891$ \\
\bottomrule
\end{tabular*}
\par\vspace{3pt}
{\resultnotesize\raggedright
Changes to the agent can affect simulator and evaluator costs through the dialogue.\par
\textcolor{resultdiag}{Gray} marks the diagnostic ACE test in S02 after failed Selection. $\ddagger$ indicates native routing on every task in both seeds.\par
}
\end{minipage}
\end{table}

\begin{table}[!htbp]
\centering
\begin{minipage}{0.90\linewidth}
\captionsetup{justification=raggedright,singlelinecheck=false}
\caption{\textcolor{black}{HarnessMM decision reuse and routing on held-out tasks. Routing, action-bank generation, and certified callback substitutions by HarnessMM on Test.}}
\label{tab:activation}
\centering\small
\renewcommand{\arraystretch}{1.14}
\setlength{\tabcolsep}{5pt}
\begin{tabularx}{\linewidth}{@{}l*{6}{>{\centering\arraybackslash}X}@{}}
\toprule
& \multicolumn{2}{c}{ALFWorld} & \multicolumn{2}{c}{$\tau^2$-Bench} & \multicolumn{2}{c@{}}{AppWorld} \\
\cmidrule(lr){2-3}\cmidrule(lr){4-5}\cmidrule(l){6-7}
Metric & S01 & S02 & S01 & S02 & S01 & S02 \\
\midrule
Test tasks & \makebox[1.5em][r]{$274$} & \makebox[1.5em][r]{$274$} & \makebox[1.5em][r]{$60$} & \makebox[1.5em][r]{$60$} & \makebox[1.5em][r]{$585$} & \makebox[1.5em][r]{$585$} \\
\midrule[0.3pt]
Routed tasks & \makebox[1.5em][r]{$0$} & \makebox[1.5em][r]{$274$} & \makebox[1.5em][r]{$0$} & \makebox[1.5em][r]{$0$} & \makebox[1.5em][r]{$0$} & \makebox[1.5em][r]{$386$} \\
Author calls & \makebox[1.5em][r]{$0$} & \makebox[1.5em][r]{$274$} & \makebox[1.5em][r]{$0$} & \makebox[1.5em][r]{$0$} & \makebox[1.5em][r]{$0$} & \makebox[1.5em][r]{$386$} \\
Nonempty banks & \makebox[1.5em][r]{$0$} & \makebox[1.5em][r]{$0$} & \makebox[1.5em][r]{$0$} & \makebox[1.5em][r]{$0$} & \makebox[1.5em][r]{$0$} & \makebox[1.5em][r]{$8$} \\
Certified substitutions & \makebox[1.5em][r]{$0$} & \makebox[1.5em][r]{$0$} & \makebox[1.5em][r]{$0$} & \makebox[1.5em][r]{$0$} & \makebox[1.5em][r]{$0$} & \makebox[1.5em][r]{$\mathbf{6}$} \\
\midrule[0.3pt]
Status & Pass\resultmark{\ddagger} & Pass & Pass\resultmark{\ddagger} & Pass\resultmark{\ddagger} & No finalist\resultmark{\dagger} & \textcolor{resultdiag}{Diag} \\
\bottomrule
\end{tabularx}
\par\vspace{3pt}
{\resultnotesize\raggedright
Routed tasks enter bank generation. Author calls generate action banks. Bold marks nonzero counts of replaced callbacks.\par
Pass indicates a policy that passed Selection. \textcolor{resultdiag}{Diag} indicates a diagnostic test after failed Selection.\par
$\dagger$ No finalist reached Selection, so the run reused $\Hbase$ results. $\ddagger$ The router chose native execution for every test task.\par
}
\end{minipage}
\end{table}

\clearpage

\begin{figure}[htbp]
\centering
\includegraphics[width=\textwidth]{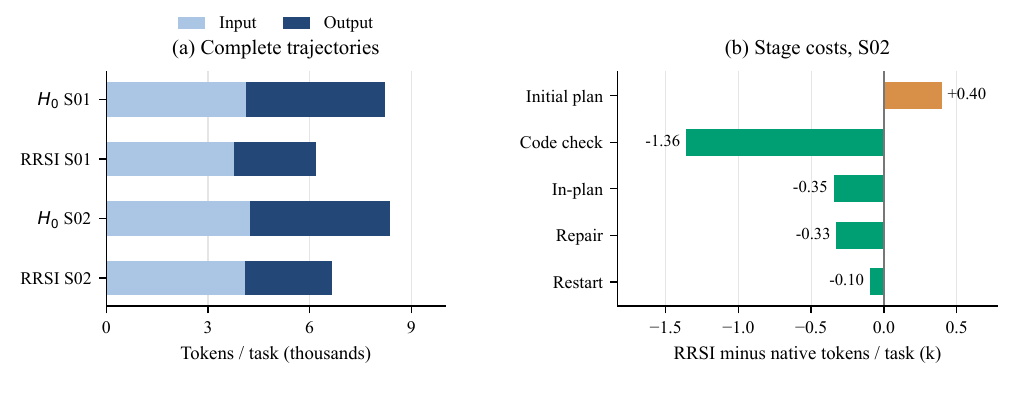}
\caption{\textbf{RRSI reduced the cost of existing calls on ALFWorld.} (a) Bars show mean input and output tokens per task for each test seed. (b) Each stage contributes to the cost difference over 274 paired tasks in S02. Negative values indicate savings. Both policies made one initial planning call and one code check per task. Planning cost rose and checking cost fell. Only S02 has stage labels for both policies.}
\label{fig:alf-components}
\end{figure}

\subsection{Search expenditure and amortization}
\label{app:amortization}
For a policy that saves an average of $\Delta C>0$ tokens per task, we divide its search and selection cost (\cref{tab:searchcost}) by $\Delta C$ and round up to a whole number of tasks. This cost includes failed attempts charged to the reported search. It excludes baseline archive construction and final testing. We count tokens from both models equally and assume that the observed mean savings persist.

For RRSI on ALFWorld, including the additional costs in \cref{tab:additional-costs} raises the break-even estimate from 79,542 to 79,896 tasks in S01 and from 87,461 to 87,534 in S02.

In both HotpotQA runs, candidate evaluation accounted for nearly all of AFlow's search and selection costs (\cref{tab:searchcost}). On ALFWorld, RRSI spent more tokens proposing revisions than evaluating them in S01. The balance reversed in S02.

\begin{figure}[!ht]
\centering
\includegraphics[width=\textwidth]{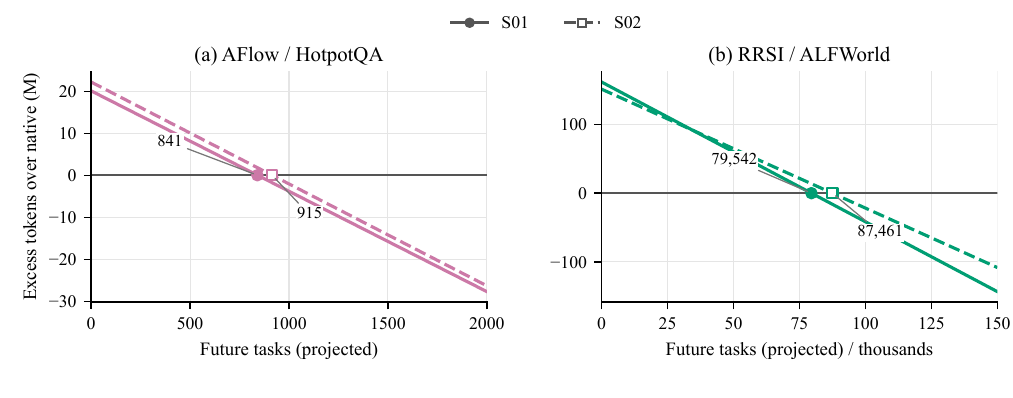}
\caption{\textbf{Projected token cost relative to native execution.} Each curve starts at the search and selection cost in \cref{tab:searchcost} and falls by the mean saving per task. Labels mark the break-even points. The ALFWorld axis is in thousands of tasks.}
\label{fig:amortization}
\end{figure}

\clearpage
\begin{table}[!htbp]
\centering
\begin{minipage}{0.96\linewidth}
\captionsetup{justification=raggedright,singlelinecheck=false}
\caption{Search and selection costs by method, benchmark, and seed.}
\label{tab:searchcost}
\centering\small
\renewcommand{\arraystretch}{1.14}
\setlength{\tabcolsep}{5pt}
\begin{tabular*}{\linewidth}{@{\extracolsep{\fill}}lcrrrrrrl@{\hspace{0.8em}}}
\toprule
& & \multicolumn{2}{c}{Search activity} & \multicolumn{3}{c}{Token cost (M)} & & \\
\cmidrule(lr){3-4}\cmidrule(lr){5-7}
Benchmark & Seed & Proposals & Rounds & Improver & Evaluation & Total & Hours & Status \\
\midrule
\rowcolor{resultband}[0pt][0pt]
\multicolumn{9}{@{}l@{}}{\strut\hspace{4pt}\textbf{GEPA-P}} \\
\multirow{2}{*}{IFB} & S01 & 9 & 16 & 0.220 & 4.843 & 5.063 & 19.76 & Pass \\
 & S02 & 11 & 19 & 0.241 & 3.358 & 3.599 & 14.57 & Pass \\
\addlinespace[1.5pt]
\multirow{2}{*}{ALF} & S01 & 33 & 36 & 0.663 & 45.755 & 46.418 & 64.88 & Pass \\
 & S02 & 70 & 76 & 1.429 & 116.446 & 117.874 & 84.01 & Pass \\
\addlinespace[1.5pt]
\multirow{2}{*}{HQA} & S01 & 25 & 29 & 0.281 & 76.229 & 76.510 & 28.32 & Pass \\
 & S02 & 19 & 22 & 0.209 & 65.126 & 65.334 & 20.26 & Pass \\
\addlinespace[1.5pt]
\multirow{2}{*}{TAU} & S01 & 13 & 16 & 0.148 & 79.328 & 79.476 & 13.88 & Pass \\
 & S02 & 15 & 16 & 0.176 & 87.840 & 88.017 & 20.80 & Pass \\
\addlinespace[1.5pt]
\multirow{2}{*}{APP} & S01 & 10 & 12 & 0.820 & 67.534 & 68.354 & 10.76 & \textcolor{resultdiag}{Diag} \\
 & S02 & 4 & 6 & 0.457 & 16.578 & 17.035 & 5.13 & No finalist\resultmark{\dagger} \\
\addlinespace[3pt]
\rowcolor{resultband}[0pt][0pt]
\multicolumn{9}{@{}l@{}}{\strut\hspace{4pt}\textbf{ACE}} \\
\multirow{2}{*}{IFB} & S01 & 26 & 27 & 0.973 & 8.614 & 9.587 & 30.37 & Pass \\
 & S02 & 9 & 9 & 0.244 & 2.882 & 3.126 & 10.53 & Pass \\
\addlinespace[1.5pt]
\multirow{2}{*}{ALF} & S01 & 23 & 25 & 3.137 & 33.841 & 36.978 & 49.10 & Pass \\
 & S02 & 21 & 28 & 3.306 & 33.192 & 36.499 & 34.29 & Pass \\
\addlinespace[1.5pt]
\multirow{2}{*}{HQA} & S01 & 21 & 25 & 2.675 & 98.909 & 101.584 & 31.57 & Pass \\
 & S02 & 9 & 10 & 1.507 & 25.026 & 26.532 & 8.28 & Pass \\
\addlinespace[1.5pt]
\multirow{2}{*}{TAU} & S01 & 13 & 13 & 2.031 & 87.651 & 89.682 & 20.74 & Pass \\
 & S02 & 12 & 12 & 1.640 & 55.255 & 56.896 & 15.44 & \textcolor{resultdiag}{Diag} \\
\addlinespace[1.5pt]
\multirow{2}{*}{APP} & S01 & 5 & 6 & 1.012 & 29.479 & 30.490 & 5.01 & No finalist\resultmark{\dagger} \\
 & S02 & 5 & 6 & 1.263 & 12.945 & 14.208 & 4.50 & No finalist\resultmark{\dagger} \\
\addlinespace[3pt]
\rowcolor{resultband}[0pt][0pt]
\multicolumn{9}{@{}l@{}}{\strut\hspace{4pt}\textbf{RRSI}} \\
\multirow{2}{*}{IFB} & S01 & 19 & 9 & 3.006 & 4.356 & 7.362 & 20.24 & \textcolor{resultdiag}{Diag} \\
 & S02 & 22 & 12 & 4.499 & 6.660 & 11.159 & 22.42 & Pass \\
\addlinespace[1.5pt]
\multirow{2}{*}{ALF} & S01 & 70 & 63 & 86.542 & 75.212 & 161.754 & 91.24 & Pass \\
 & S02 & 68 & 56 & 65.356 & 86.002 & 151.358 & 78.25 & Pass \\
\addlinespace[1.5pt]
\multirow{2}{*}{HQA} & S01 & 5 & 6 & 5.209 & 10.209 & 15.418 & 7.98 & No finalist\resultmark{\dagger} \\
 & S02 & 14 & 18 & 18.379 & 49.333 & 67.712 & 20.04 & Pass \\
\addlinespace[1.5pt]
\multirow{2}{*}{TAU} & S01 & 7 & 8 & 8.021 & 41.275 & 49.296 & 14.44 & Pass \\
 & S02 & 29 & 33 & 44.727 & 206.695 & 251.422 & 42.69 & Pass \\
\addlinespace[1.5pt]
\multirow{2}{*}{APP} & S01 & 7 & 7 & 6.396 & 34.296 & 40.692 & 12.10 & \textcolor{resultdiag}{Diag} \\
 & S02 & 5 & 6 & 6.730 & 23.866 & 30.596 & 7.87 & No finalist\resultmark{\dagger} \\
\addlinespace[3pt]
\rowcolor{resultband}[0pt][0pt]
\multicolumn{9}{@{}l@{}}{\strut\hspace{4pt}\textbf{AFlow}} \\
\multirow{2}{*}{IFB} & S01 & 8 & 10 & 0.175 & 2.269 & 2.444 & 8.98 & Pass \\
 & S02 & 15 & 16 & 0.291 & 3.028 & 3.319 & 11.52 & Pass \\
\addlinespace[1.5pt]
\multirow{2}{*}{HQA} & S01 & 13 & 16 & 0.811 & 19.278 & 20.089 & 15.15 & Pass \\
 & S02 & 13 & 18 & 0.742 & 21.453 & 22.195 & 17.11 & Pass \\
\addlinespace[3pt]
\rowcolor{resultband}[0pt][0pt]
\multicolumn{9}{@{}l@{}}{\strut\hspace{4pt}\textbf{HarnessMM}} \\
\multirow{2}{*}{ALF} & S01 & 8 & 15 & 0.433 & 37.319 & 37.752 & 50.79 & Pass\resultmark{\ddagger} \\
 & S02 & 5 & 11 & 0.299 & 26.359 & 26.658 & 42.68 & Pass \\
\addlinespace[1.5pt]
\multirow{2}{*}{TAU} & S01 & 13 & 18 & 0.575 & 61.089 & 61.664 & 16.15 & Pass\resultmark{\ddagger} \\
 & S02 & 15 & 26 & 0.862 & 59.549 & 60.411 & 22.36 & Pass\resultmark{\ddagger} \\
\addlinespace[1.5pt]
\multirow{2}{*}{APP} & S01 & 5 & 6 & 0.146 & 50.282 & 50.428 & 15.04 & No finalist\resultmark{\dagger} \\
 & S02 & 6 & 8 & 0.218 & 59.544 & 59.761 & 16.74 & \textcolor{resultdiag}{Diag} \\
\bottomrule
\end{tabular*}
\par\vspace{3pt}
{\resultnotesize\raggedright
Total combines improver and evaluation costs before rounding, in millions of tokens. Hours give the original elapsed search time.\par
Totals exclude baseline archive construction, final testing, and the additional costs in \cref{tab:additional-costs}.\par
Pass indicates a qualifying policy. \textcolor{resultdiag}{Diag} marks a diagnostic test after failed Selection.\par
$\dagger$ Runs with no finalist reused $\Hbase$ results. $\ddagger$ The router chose native execution on every test task.\par
}
\end{minipage}
\end{table}

\clearpage
\section{Mechanism Controls and Attribution Limits}
\label{app:ablations}

\subsection{Three-arm evaluation of callback reuse}
During HarnessMM search, we evaluated a fixed policy on Evolve with at most two candidate actions, one fast substitution step, and the allowed stages for each benchmark (\cref{tab:ablation}). The native arm runs $\Hbase$. The authorship-only arm generates an action bank and retains all native callbacks. The enabled arm permits guarded substitutions.

We pooled screening batches of $n=10$ tasks and counted each task--seed pair once. Repeated records had identical values in all three arms. \Cref{tab:ablation} reports the resulting sample sizes.

Generating a bank can change the current action even if the agent never uses the bank again. The enabled and authorship-only arms can then follow different trajectories. Their cost difference includes these changes. A certificate identifies a replaced callback but gives no estimate of its output length had it run.

\subsection{Attribution to individual edits}
\label{app:attribution}
Test results measure each policy as a whole. \Cref{tab:pending-ablations} pairs the observed policies with proposed comparisons that could separate the effects of individual edits or routing decisions. We did not run these component comparisons on held-out tasks.

\begin{table}[htbp]
\caption{Observed policies and proposed comparisons on Test. Each comparison would hold the remaining edits fixed. HarnessMM underwent diagnostic testing after failing Selection. The controls in \cref{tab:ablation} used a separate fixed policy on Evolve.}
\label{tab:pending-ablations}
\centering\small
\begin{tabularx}{\textwidth}{@{}>{\raggedright\arraybackslash}p{0.17\textwidth}>{\raggedright\arraybackslash}p{0.28\textwidth}Y@{}}
\toprule
Method and run & Observed policy on Test & Proposed comparisons (unevaluated) \\
\midrule
AFlow\newline HQA/S01 & Full workflow, 54.30\% exact match and 6,399.36 tokens per task &
Restore native demonstrations while retaining the final formatting instruction. Separately, remove the formatting instruction while retaining the selected demonstration schedule. \\
\addlinespace
RRSI\newline ALF/S02 & Full policy, 96.72\% success and 6,653.51 tokens per task &
Remove the local syntax check and its instruction to the checker. Separately, restore the native initial planning instruction and demonstration notes. \\
\addlinespace
HarnessMM\newline APP/S02 & Diagnostic policy with the learned router (\cref{tab:perseed}) &
Generate banks on routed tasks with substitution disabled. Separately, force bank generation on all tasks using the final policy without the router. \\
\bottomrule
\end{tabularx}
\end{table}

\clearpage
\section{Selected Artifacts and Inherited Changes}
\label{app:lineages}

We traced each tested policy through its parent revisions. Depth counts accepted parent--child links from $\Hbase$ or, for AFlow, the native workflow wrapper. Revising an RRSI proposal before evaluation leaves its depth unchanged. Variants drafted from the same parent are siblings. The five diagnostic tests excluded from the Test columns of \cref{tab:generations} add four first-generation policies and one later descendant. Across all 34 runs that tested a candidate, 16 tested a first-generation policy and 18 a later descendant. \Cref{tab:candidate-index} identifies the candidates and ancestors discussed below.

\subsection{How AFlow reduced repeated demonstrations on HotpotQA}
\label{app:aflow-edits}
The native workflow sends every demonstration and all current retrieved paragraphs on each reasoning and final-answer call. \Cref{tab:hqa-lineage} traces how the cost and quality of each revision changed on Evolve and Selection.

\medskip\noindent\textbf{S01, round 7 (depth 3).}\par
Round 1 capped demonstrations at three for both reasoning and final answering. Round 5 omitted demonstrations from the final request and added the following instruction.
\begin{quote}\small
Use the retrieved evidence and accepted reasoning to resolve the current question. Return only \texttt{The answer is <answer>.} Give the precise entity, value, or yes/no requested, without explanation or extra alternatives.
\end{quote}
Round 7 retained up to three demonstrations on the first reasoning call and omitted them from all later calls.

\medskip\noindent\textbf{S02, round 8 (depth 3).}\par
The first two nominees belonged to a separate branch. The selected lineage began in round 4 with a cap of two demonstrations at both stages. Round 7 removed demonstrations from final answering. Round 8 lowered the cap to one per reasoning call. The final-answer instruction remained unchanged.

\clearpage
\subsection{Stopping and retrieval instructions in RRSI on HotpotQA}
\label{app:rrsi-edits}
In S02, RRSI first nominated the selected policy in round 6, after four generations of edits. Round 1 introduced evidence-based stopping and a rule for deciding when a comparison has enough evidence. Round 3 specified that the harness accepts only the first sentence. Round 4 replaced generic guidance on continuing the search with instructions for focused BM25 queries. Round 6 specified the final answer format. The full instructions follow.
\begin{lstlisting}
Only the FIRST sentence of your response is accepted; all later sentences are discarded. When answering, start with the answer marker, not an explanation, and stop after that sentence. When the current retrieved evidence establishes the complete answer, make this one next sentence exactly "The answer is <answer>." rather than explaining the conclusion and searching it again. For a comparison, an exact count for one entity and a strictly larger evidenced lower bound for the other suffice; an exhaustive count is unnecessary. Check both comparison entities and the requested relation. An earlier accepted assertion alone is not additional evidence; retain source-backed corrections over unsupported assertions. Otherwise your sentence becomes a BM25 query: output only the unresolved entity's exact name, optionally one discriminating attribute, ending in a period. Omit search-intent prose and known comparison facts. After irrelevant results, try the entity name alone.

Final: Return only "The answer is <answer>." Use the retrieved evidence to answer the current question; omit explanation.
\end{lstlisting}
The round-4 revision had a lower cost ratio than its parent on their respective Evolve batches. On the same Selection tasks, the ordering reversed (0.901 for round 4 versus 0.896 for round 3). The final policy achieved a cost ratio of 0.864 on Selection and 0.865 on Test, with exact match changing by $-2.0$ and $+3.5$ pp, respectively.

\begin{table}[!htbp]
\centering
\begin{minipage}{0.95\linewidth}
\captionsetup{justification=raggedright,singlelinecheck=false}
\caption{Revision histories of the three HotpotQA policies selected for testing.}
\label{tab:hqa-lineage}
\centering\small
\renewcommand{\arraystretch}{1.17}
\setlength{\tabcolsep}{4pt}
\setlength{\aboverulesep}{1.6pt}\setlength{\belowrulesep}{2pt}
\begin{tabular*}{\linewidth}{@{\extracolsep{\fill}}lrrrrrrrc@{}}
\toprule
& \multicolumn{3}{c}{Revision history} & \multicolumn{2}{c}{Evolve} & \multicolumn{3}{c@{}}{Selection} \\
\cmidrule(lr){2-4}\cmidrule(lr){5-6}\cmidrule(l){7-9}
Lineage & Round & Parent & Depth & $\Delta Q$ (pp) & $C/C_0$ & $\Delta Q$ (pp) & $C/C_0$ & Gate \\
\midrule
\multirow{4}{*}{\shortstack[l]{\textbf{RRSI}\\[2pt]S02}} & 1 & $\Hbase$ & 1 & $+$5.0 & 0.985 & $+$0.0 & 0.966 & Pass \\
 & 3 & 1 & 2 & $+$3.0 & 0.910 & $-$2.0 & 0.896 & Pass \\
 & 4 & 3 & 3 & $+$3.0 & 0.793 & $-$2.0 & 0.901 & Pass \\
 & \textbf{6}\rlap{\kern0.1em\raisebox{0.5ex}{\footnotesize$\star$}} & 4 & 4 & $+$0.0 & 0.822 & $-$2.0 & 0.864 & Pass \\
\midrule[0.3pt]
\multirow{3}{*}{\shortstack[l]{\textbf{AFlow}\\[2pt]S01}} & 1 & Native & 1 & $+$2.0 & 0.328 & \textbf{$-$5.0} & 0.316 & Fail \\
 & 5 & 1 & 2 & $+$0.0 & 0.274 & $+$0.0 & 0.275 & Pass \\
 & \textbf{7}\rlap{\kern0.1em\raisebox{0.5ex}{\footnotesize$\star$}} & 5 & 3 & $+$0.0 & 0.204 & $-$1.0 & 0.197 & Pass \\
\midrule[0.3pt]
\multirow{3}{*}{\shortstack[l]{\textbf{AFlow}\\[2pt]S02}} & 4 & Native & 1 & $+$0.0 & 0.267 & \textbf{$-$3.0} & 0.260 & Fail \\
 & 7 & 4 & 2 & $+$5.0 & 0.225 & $+$2.0 & 0.217 & Pass \\
 & \textbf{8}\rlap{\kern0.1em\raisebox{0.5ex}{\footnotesize$\star$}} & 7 & 3 & $+$7.0 & 0.203 & $+$2.0 & 0.172 & Pass \\
\bottomrule
\end{tabular*}
\par\vspace{3pt}
{\resultnotesize\raggedright
Round and Parent give first nomination rounds. Depth counts inherited revisions. Native denotes the original AFlow workflow.\par
Evolve uses paired batches. Selection uses fixed tasks per seed. $\star$ marks a tested policy. Bold Selection values violate a threshold.\par
}
\end{minipage}
\end{table}

\clearpage
\subsection{Planning and code checking in RRSI on ALFWorld}
\label{app:rrsi-alf-edits}
The selected RRSI policies first appeared in round 57 of S01 and round 43 of S02. Both combined concise planning instructions and shorter demonstration notes with a local syntax check. The helper inspects the generated plan without executing it. If it cannot identify a unique snippet or verify its syntax, the model follows the native review procedure. The S02 instruction specifies when to use the helper's result.
\begin{lstlisting}
Use the local syntax preflight result when supplied. A PASSED result establishes Python syntax validity for the exact [Code] snippet: return [Decision] No directly, without repeating the syntax analysis or proposing semantic, API, task or checkpoint changes. The preflight does not execute the code. If it is unavailable or did not pass, perform the native syntax review and follow the native decision/revised-code contract. Do not infer a pass from missing evidence.
\end{lstlisting}
The S01 instruction restricts the helper to the same syntax check.

\paragraph{S01. A later revision met the quality threshold.}
The first policy in the lineage, from round 2, introduced the syntax helper and checker instruction. Its Selection cost ratio was 0.867 at unchanged success. Round 3 shortened plan comments and brought the ratio to 0.801. Later generations revised how the harness presented identifiers and guided repairs. They also added selective search skills and memory for visible searches within an episode. \textcolor{black}{It retained native actions and model calls.}

For examination tasks, the round-57 revision instructed the agent to acquire the target object before activating the requested light (\cref{tab:alf-lineage}). On Test, its cost ratio was 0.752 and its success rate was 0.36~pp above $\Hbase$.

\paragraph{S02. Cost varied across intermediate revisions.}
Round 1 introduced compact planning instructions and achieved a Selection cost ratio of 0.852. Round 3 added a local syntax check and lowered the ratio to 0.775. By round 20, at depth ten, the ratio had risen to 0.893. The selected policy at depth 26 reached 0.753 with a $+3.125$ pp change in success on Selection and 0.794 with a $+1.46$ pp change on Test.

The final policy combined the syntax check with a reminder to refresh repeated searches, exact comparisons of numbered blocks for restart decisions, and instructions for planning, ranking, and repair. Round 41 shortened notes in demonstrations. Round 43 shortened the generated ranking queries while preserving the full candidate list and required output format.

\begin{table}[!htbp]
\centering
\begin{minipage}{0.95\linewidth}
\captionsetup{justification=raggedright,singlelinecheck=false}
\caption{\textcolor{black}{Successive RRSI revisions selected on ALFWorld. Selected milestones in the two RRSI revision histories on ALFWorld.}}
\label{tab:alf-lineage}
\centering\small
\renewcommand{\arraystretch}{1.03}
\setlength{\tabcolsep}{4pt}
\setlength{\aboverulesep}{1.1pt}\setlength{\belowrulesep}{1.5pt}
\begin{tabular*}{\linewidth}{@{\extracolsep{\fill}}lrrrrrrrc@{}}
\toprule
& \multicolumn{3}{c}{Revision history} & \multicolumn{2}{c}{Evolve} & \multicolumn{3}{c@{}}{Selection} \\
\cmidrule(lr){2-4}\cmidrule(lr){5-6}\cmidrule(l){7-9}
Seed & Round & Parent & Depth & $\Delta Q$ (pp) & $C/C_0$ & $\Delta Q$ (pp) & $C/C_0$ & Gate \\
\midrule
\multirow{6}{*}{\textbf{S01}} & 2 & $\Hbase$ & 1 & $-$1.00 & 0.876 & $+$0.00 & 0.867 & Pass \\
 & 3 & 2 & 2 & $+$0.00 & 0.798 & $-$0.78 & 0.801 & Pass \\
 & 12 & 11 & 10 & $+$2.00 & 0.765 & $-$0.78 & 0.788 & Pass \\
 & 39 & 33 & 19 & $+$0.00 & 0.677 & \textbf{$-$2.34} & 0.747 & Fail \\
 & 54 & 51 & 23 & $+$0.00 & 0.654 & \textbf{$-$2.34} & 0.719 & Fail \\
 & \textbf{57}\rlap{\kern0.1em\raisebox{0.5ex}{\footnotesize$\star$}} & 54 & 24 & $-$1.00 & 0.715 & $-$1.56 & 0.720 & Pass \\
\midrule[0.45pt]
\multirow{6}{*}{\textbf{S02}} & 1 & $\Hbase$ & 1 & $+$1.00 & 0.929 & $+$2.34 & 0.852 & Pass \\
 & 3 & 1 & 2 & $+$1.00 & 0.765 & $+$1.56 & 0.775 & Pass \\
 & 20 & 15 & 10 & $+$0.00 & 0.844 & $+$0.00 & 0.893 & Pass \\
 & 35 & 33 & 22 & $+$6.00 & 0.788 & $+$2.34 & 0.794 & Pass \\
 & 41 & 38 & 25 & $+$5.00 & 0.773 & $+$1.56 & 0.792 & Pass \\
 & \textbf{43}\rlap{\kern0.1em\raisebox{0.5ex}{\footnotesize$\star$}} & 41 & 26 & $+$2.00 & 0.742 & $+$3.12 & 0.753 & Pass \\
\bottomrule
\end{tabular*}
\par\vspace{3pt}
{\resultnotesize\raggedright
Round and Parent give first nomination rounds. Depth counts inherited revisions. The archive includes all intermediate revisions.\par
Evolve uses paired batches. Selection uses fixed tasks per seed. $\star$ marks a tested policy. Bold Selection values violate a threshold.\par
}
\end{minipage}
\end{table}

\begin{samepage}
On ALFWorld, GEPA-P selected instructions at depths two and three in S01 and S02, respectively. These instructions applied at fewer stages than the RRSI edits (\cref{tab:injection}). \textcolor{black}{We did not test either method against equal-budget direct search.}
\end{samepage}

\section{Search Histories and Retrospective Selection}
\label{app:search}
\label{app:search-figures}

\subsection{When the selected policies emerged}
\label{app:search-findings}
Across 40 searches, 410 evaluations reached $n+m$ tasks and 265 ended after the initial $n$. We evaluated all 269 nominees on Selection after search ended.

AFlow continued through rounds 16 and 18 on HotpotQA. After nominating the eventual winners, it spent another 5.73 million Evolve evaluation tokens in S01 and 5.50 million in S02. Earlier nominees from rounds 5 and 2, respectively, also qualified at higher cost.

On HotpotQA, RRSI found a qualifying policy only in S02. It first nominated that policy in round 6 and spent another 11.39 million evaluation tokens through round 18. A round-12 descendant reached a Selection cost ratio of 0.903, compared with 0.864 for its ancestor at the same $-2$ pp change in exact match. S01 ended after six rounds with no nominees.

On ALFWorld, RRSI spent a further 4.23 million Evolve evaluation tokens in S01 and 7.26 million in S02 after nominating the eventual winners (\cref{tab:search-milestones}). These amounts represented 8.0\% and 12.9\% of the respective totals through rounds 63 and 56. GEPA-P first nominated its selected S02 policy in round 44. Subsequent evaluations used 31.38 million tokens, or 45.0\% of the total spent on Evolve evaluations in that run.

On ALFWorld, ACE first nominated its selected policies in round 13 of S01 (depth 10) and round 21 of S02 (depth 11). All five HarnessMM searches that tested a candidate selected a first-generation policy.

\subsection{Evaluation costs during search}
\Cref{tab:search-milestones} reports cumulative evaluation costs at nomination and at the end of search. Selection costs zero tokens when there are no nominees or when all measurements are reused, as for HarnessMM on $\tau^2$-Bench in S01.

These totals count only the final trajectory of each new evaluation. \Cref{tab:searchcost} also includes additional attempts and calls to the improvement model. Some of these calls can be assigned reliably only to a run as a whole.

\subsection{Reading the search histories}
Each row shows one method. The columns report quality differences (pp) and mean cost ratios relative to the paired $\Hbase$, with common scales across rows. Gray lines mark parity. Filled circles and open squares denote S01 and S02. Filled and open stars mark the respective candidates chosen for testing. Labels give their first nomination rounds (\cref{tab:candidate-index}).

\begin{figure}[!ht]
\centering
\includegraphics[width=\textwidth]{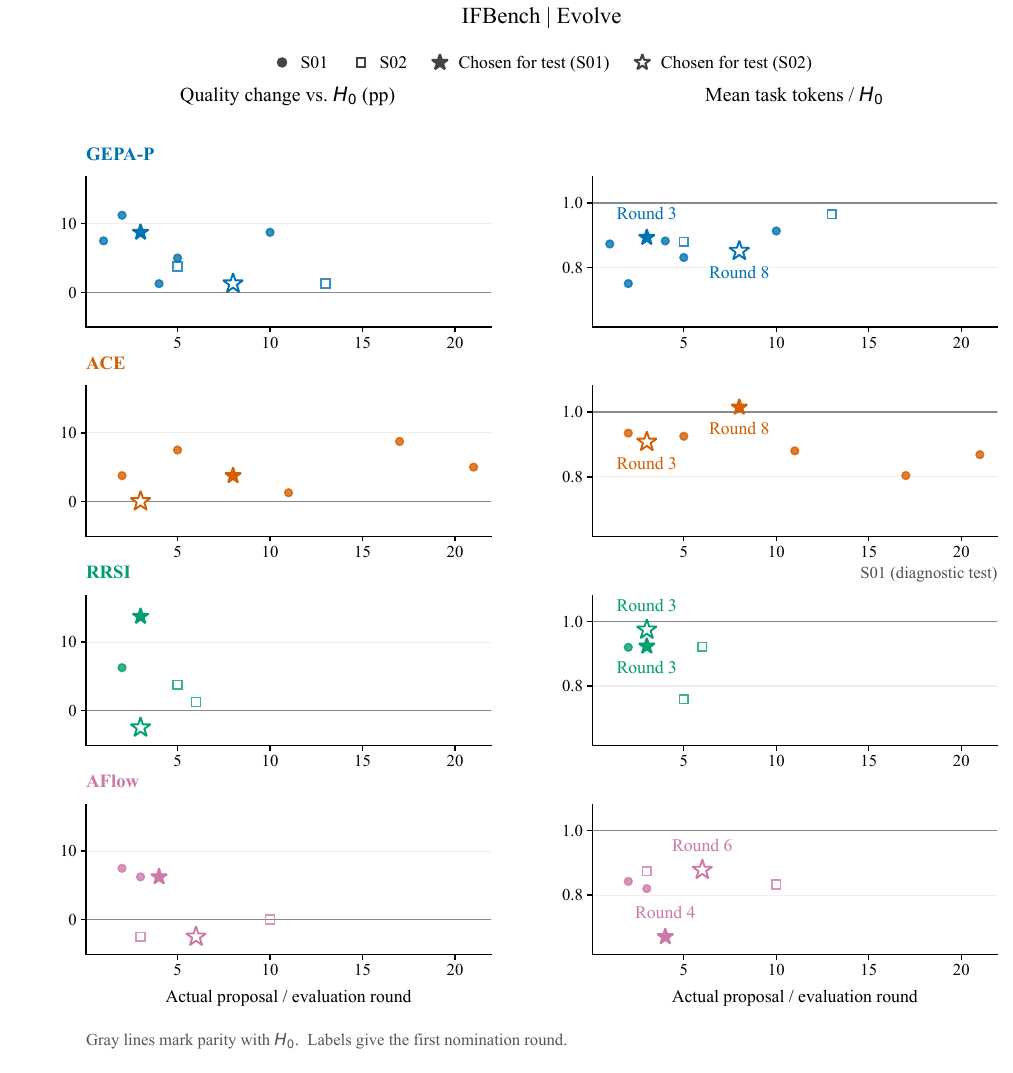}
\caption{\textbf{All six AFlow nominees used fewer tokens than $\Hbase$ on their IFBench Evolve batches.} The quality tolerance was 2.50~pp on batches of 80 tasks.}
\label{fig:evolve-IFB}
\end{figure}

\begin{figure}[!ht]
\centering
\includegraphics[width=\textwidth]{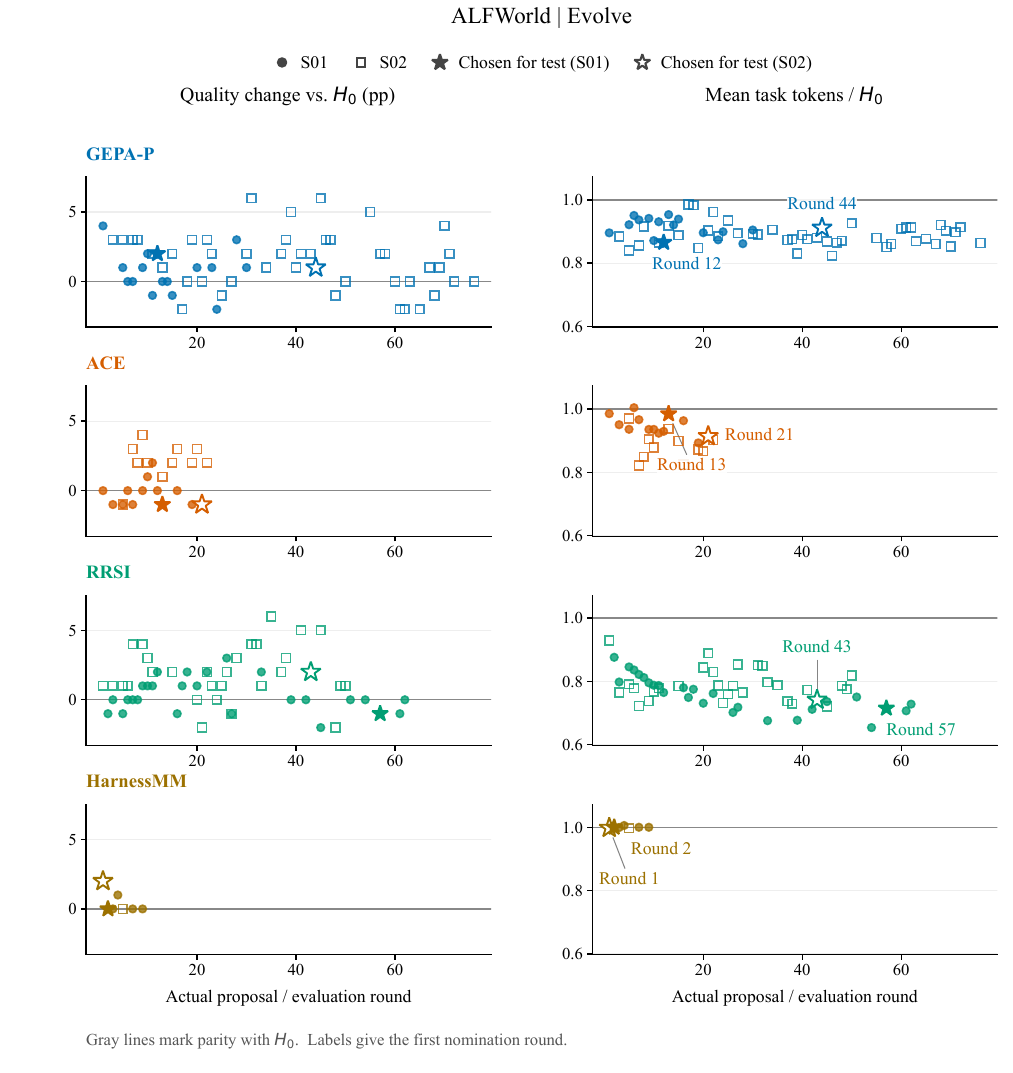}
\caption{\textbf{Every RRSI nominee on ALFWorld used fewer tokens than $\Hbase$ on its Evolve batch.} The quality tolerance was 2.00~pp on batches of 100 tasks.}
\label{fig:evolve-ALF}
\end{figure}

\begin{figure}[!ht]
\centering
\includegraphics[width=\textwidth]{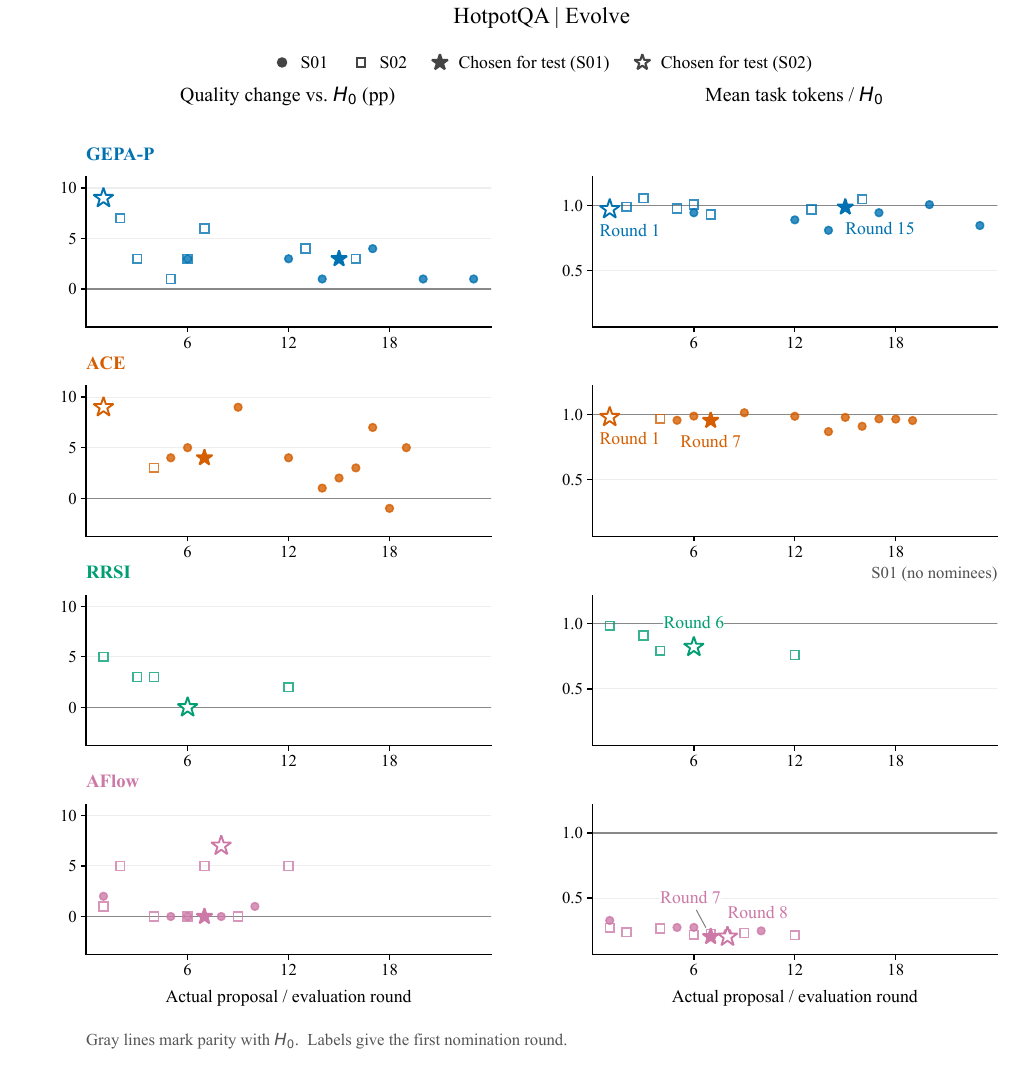}
\caption{\textbf{On HotpotQA, both selected AFlow workflows used about one-fifth as many tokens as $\Hbase$ on Evolve.} The quality tolerance was 2.00~pp on batches of 100 tasks.}
\label{fig:evolve-HQA}
\end{figure}

\begin{figure}[!ht]
\centering
\includegraphics[width=\textwidth]{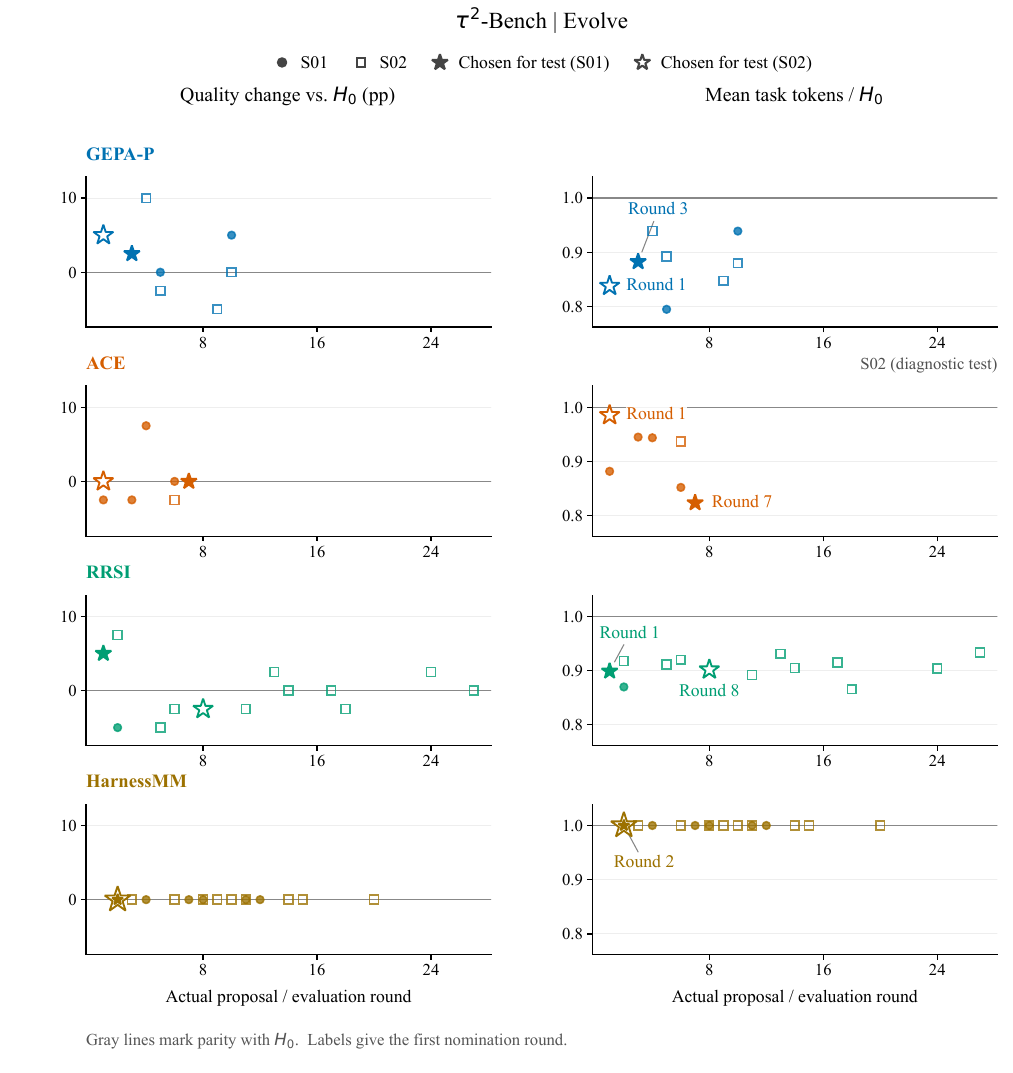}
\caption{\textbf{All HarnessMM nominees matched native quality and cost on their $\tau^2$-Bench Evolve batches.} The quality tolerance was 5.00~pp on batches of 40 tasks. The HarnessMM stars overlap at round 2 in both metrics.}
\label{fig:evolve-TAU}
\end{figure}

\paragraph{Evolve.}
\Cref{fig:evolve-IFB,fig:evolve-ALF,fig:evolve-HQA,fig:evolve-TAU} show 266 nominees. \Cref{tab:appworld-nominees} covers the other three. Each point uses the matched $n+m$ tasks from that round. Batches and parents vary across rounds, so we leave points unconnected. The common gates allow a quality loss of $200/(n+m)$~pp relative to $\Hbase$ and a cost of up to 103\% of the parent's mean. Evaluation costs include the 141 other expanded evaluations and 265 initial screens. \textcolor{black}{We tally failed proposals, abstentions, and failed router fits separately.}

\begin{figure}[!ht]
\centering
\includegraphics[width=\textwidth]{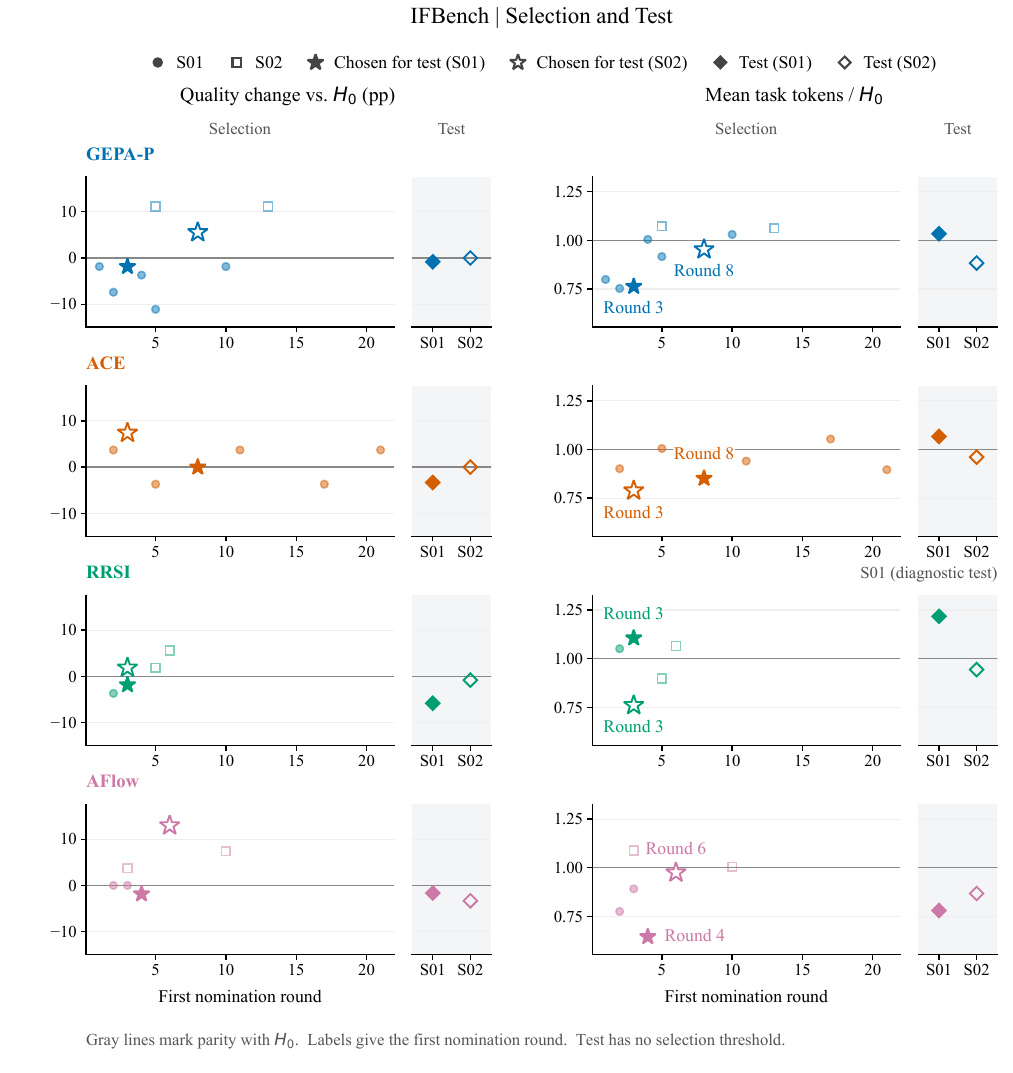}
\caption{\textbf{On the IFBench test set, both selected AFlow workflows saved tokens but lost strict prompt accuracy.} The quality tolerance was 3.70~pp on the 54-task Selection set.}
\label{fig:selection-IFB}
\end{figure}

\begin{figure}[!ht]
\centering
\includegraphics[width=\textwidth]{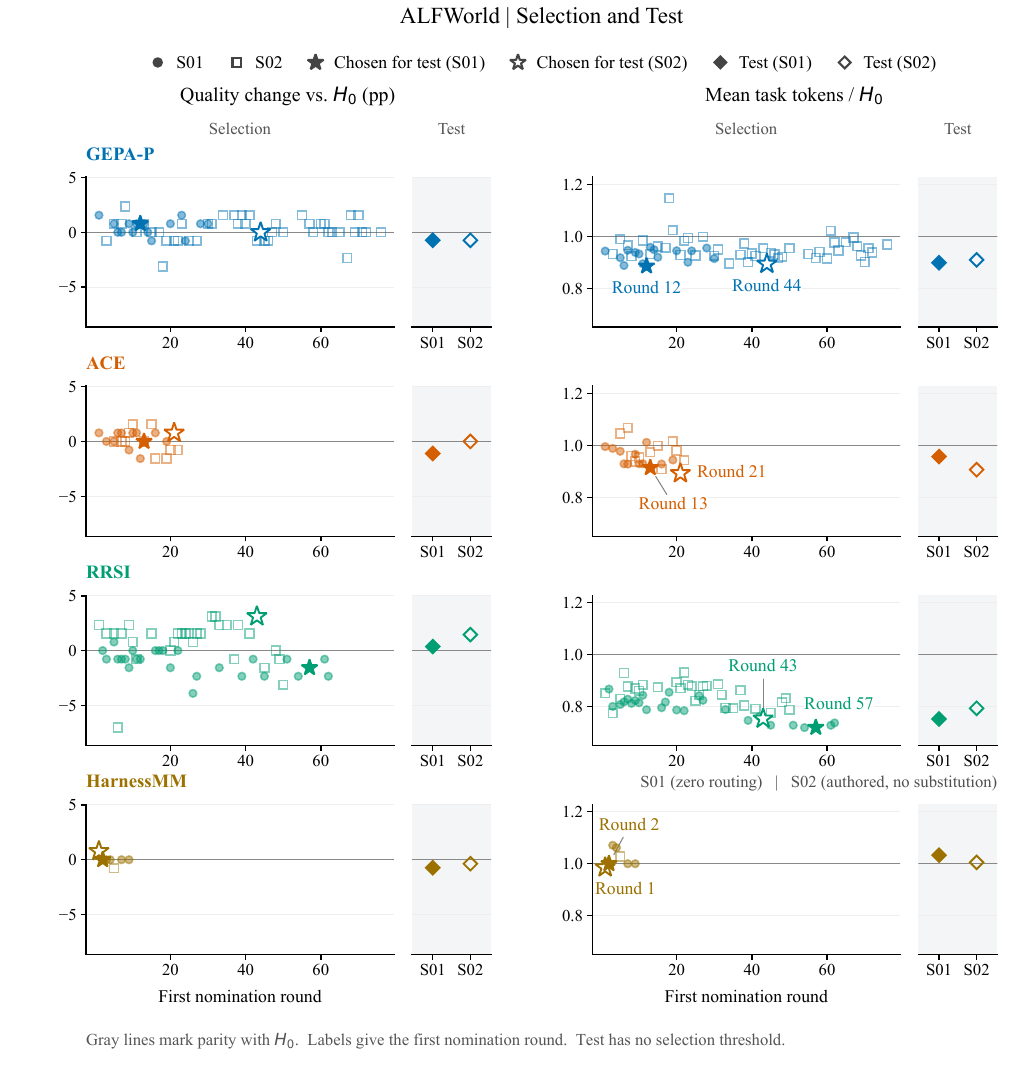}
\caption{\textbf{RRSI used fewer tokens and solved more tasks in both ALFWorld test runs.} The quality tolerance was 1.56~pp on the 128-task Selection set. HarnessMM used native execution throughout S01 and generated only empty banks in S02.}
\label{fig:selection-ALF}
\end{figure}

\begin{figure}[!ht]
\centering
\includegraphics[width=\textwidth]{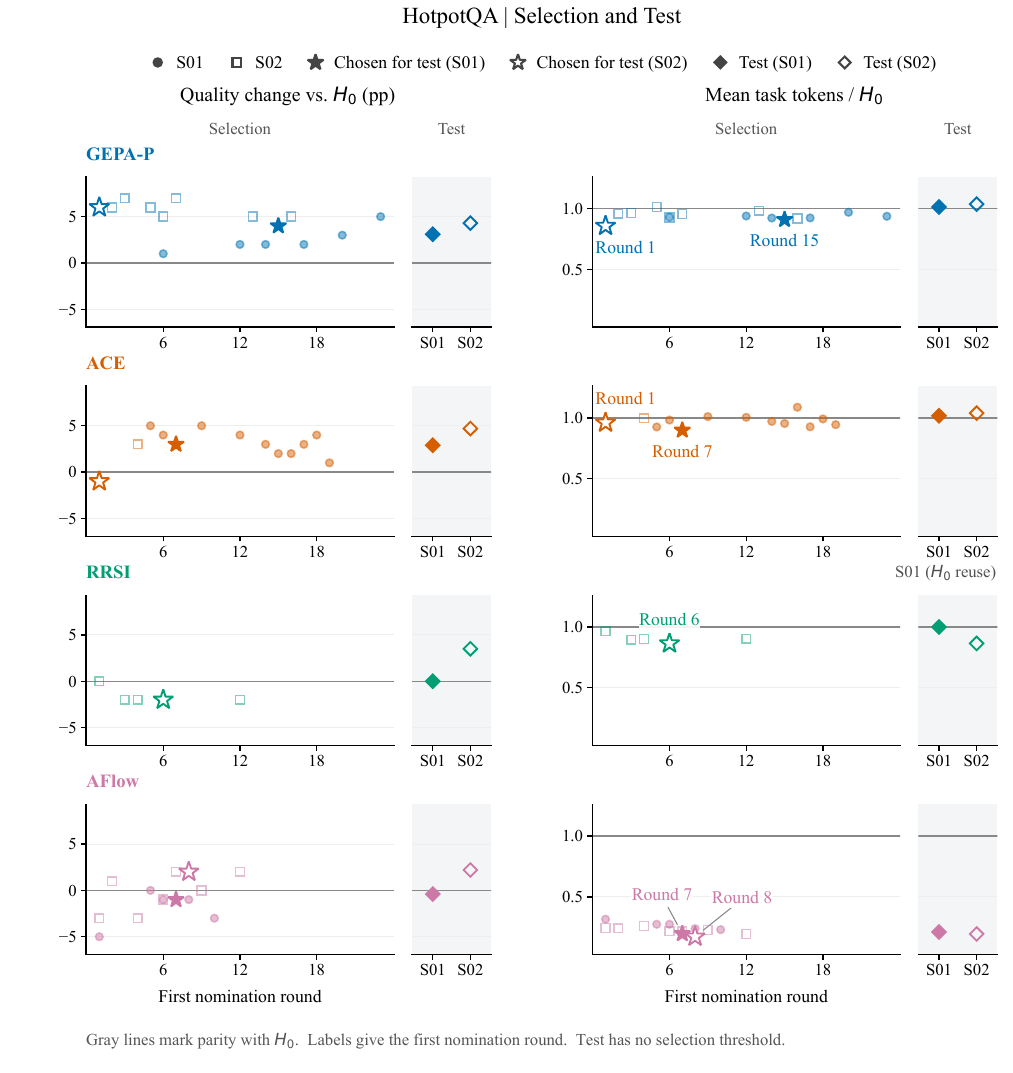}
\caption{\textbf{AFlow reduced HotpotQA test costs in both runs. RRSI produced finalists only in S02.} The quality tolerance was 2.00~pp on the 100-task Selection set.}
\label{fig:selection-HQA}
\end{figure}

\begin{figure}[!ht]
\centering
\includegraphics[width=\textwidth]{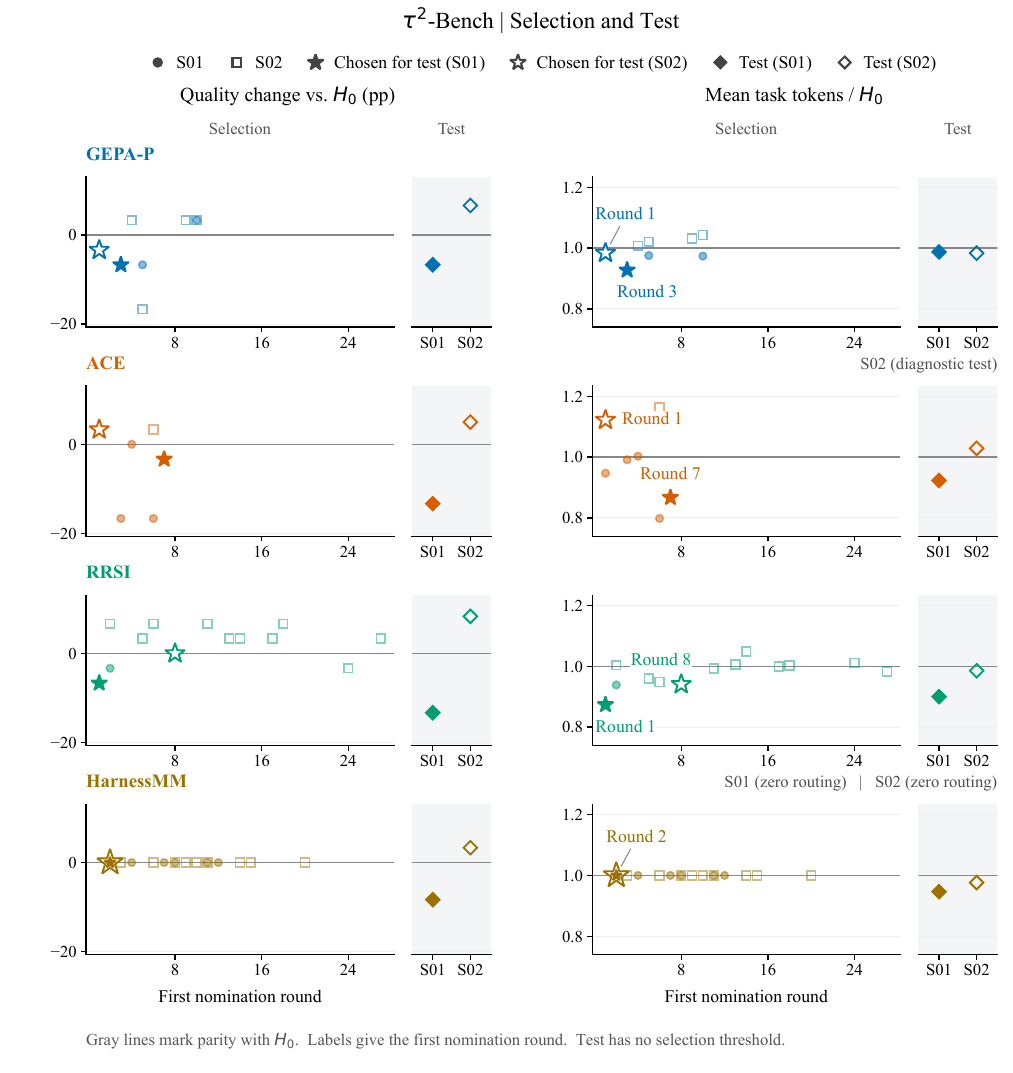}
\caption{\textbf{Both selected HarnessMM policies routed every $\tau^2$-Bench test task to the native harness.} The quality tolerance was 6.67~pp on the 30-task Selection set. The HarnessMM stars overlap at round 2 in both metrics.}
\label{fig:selection-TAU}
\end{figure}

\paragraph{Selection and Test.}
\Cref{fig:selection-IFB,fig:selection-ALF,fig:selection-HQA,fig:selection-TAU} show Selection scores by first nomination round, including 54 of the 57 nominees that failed Selection. On $N_{\rm sel}$ tasks, the cheapest policy with $\Delta Q\geq-200/N_{\rm sel}$~pp and $C/C_0\leq1$ wins. We break ties by quality, then by recorded order. The data identify the cheapest qualifying policy available at each round. Diamonds compare Test outcomes with the paired Test baseline. Selection thresholds do not apply to Test. Row notes distinguish diagnostic tests, baseline reuse, native routing on every task, and bank generation without substitution.

\paragraph{Sparse nominations on AppWorld.}
Three of eight searches produced one nominee each. On Selection, RRSI missed the quality floor, HarnessMM exceeded the cost ceiling, and GEPA-P failed both checks (\cref{tab:appworld-nominees}). We tested these nominees diagnostically and reused the paired $\Hbase$ results for the other five searches. In S01, HarnessMM never reached expanded evaluation. Five router fits yielded no usable threshold, and the method abstained once.

\clearpage
\begin{table}[!htbp]
\centering
\begin{minipage}{1\linewidth}
\captionsetup{justification=raggedright,singlelinecheck=false}
\caption{Search activity, first nomination of tested candidates, and cumulative evaluation costs.}
\label{tab:search-milestones}
\centering\small
\setlength{\tabcolsep}{2.6pt}
\renewcommand{\arraystretch}{0.98}
\setlength{\aboverulesep}{1.3pt}\setlength{\belowrulesep}{1.9pt}
\begin{tabular*}{\linewidth}{@{\extracolsep{\fill}}llcrrrrrrrrr@{}}
\toprule
\multicolumn{3}{@{}c}{Run} & \multicolumn{4}{c}{Search activity} & \multicolumn{2}{c}{Tested candidate} & \multicolumn{3}{c@{}}{Evaluation cost (M tokens)} \\
\cmidrule(r){1-3}\cmidrule(lr){4-7}\cmidrule(lr){8-9}\cmidrule(l){10-12}
Domain & Method & Seed & Rounds & $n$ only & Expanded & Nominees & First round & Depth & $E_r$ & $E_{\rm end}$ & Selection \\
\midrule
\multirow{8}{*}{\textbf{IFB}} & \multirow{2}{*}{GEPA-P} & S01 & 16 & 2 & 7 & 6 & 3 & 1 & 1.34 & 3.34 & 1.31 \\
 &  & S02 & 19 & 7 & 4 & 3 & 8 & 2 & 1.28 & 2.28 & 1.08 \\
 & \multirow{2}{*}{ACE} & S01 & 27 & 14 & 12 & 6 & 8 & 3 & 2.34 & 6.40 & 1.60 \\
 &  & S02 & 9 & 5 & 4 & 1 & 3 & 1 & 0.91 & 2.26 & 0.58 \\
 & \multirow{2}{*}{RRSI} & S01 & 9 & 12 & 5 & 2 & 3 & 2 & 2.15 & 3.39 & 0.61 \\
 &  & S02 & 12 & 11 & 11 & 3 & 3 & 1 & 1.49 & 5.60 & 1.05 \\
 & \multirow{2}{*}{AFlow} & S01 & 10 & 5 & 3 & 3 & 4 & 2 & 1.31 & 1.61 & 0.66 \\
 &  & S02 & 16 & 12 & 3 & 3 & 6 & 2 & 1.08 & 1.96 & 1.06 \\
\midrule[0.35pt]
\multirow{8}{*}{\textbf{ALF}} & \multirow{2}{*}{GEPA-P} & S01 & 36 & 11 & 22 & 16 & 12 & 2 & 10.35 & 28.19 & 15.89 \\
 &  & S02 & 76 & 18 & 52 & 45 & 44 & 3 & 38.40 & 69.79 & 46.53 \\
 & \multirow{2}{*}{ACE} & S01 & 25 & 10 & 13 & 12 & 13 & 10 & 14.27 & 19.91 & 12.26 \\
 &  & S02 & 28 & 9 & 12 & 12 & 21 & 11 & 17.24 & 19.30 & 13.84 \\
 & \multirow{2}{*}{RRSI} & S01 & 63 & 25 & 45 & 26 & 57 & 24 & 48.81 & 53.04 & 22.05 \\
 &  & S02 & 56 & 21 & 46 & 30 & 43 & 26 & 49.16 & 56.42 & 29.50 \\
 & \multirow{2}{*}{HarnessMM} & S01 & 15 & 1 & 5 & 5 & 2 & 1 & 6.44 & 30.51 & 2.29 \\
 &  & S02 & 11 & 0 & 4 & 2 & 1 & 1 & 4.89 & 22.92 & 3.36 \\
\midrule[0.35pt]
\multirow{8}{*}{\textbf{HQA}} & \multirow{2}{*}{GEPA-P} & S01 & 29 & 12 & 13 & 7 & 15 & 2 & 26.80 & 54.11 & 19.11 \\
 &  & S02 & 22 & 10 & 9 & 8 & 1 & 1 & 2.86 & 39.22 & 25.91 \\
 & \multirow{2}{*}{ACE} & S01 & 25 & 8 & 13 & 11 & 7 & 3 & 16.69 & 64.69 & 29.79 \\
 &  & S02 & 10 & 6 & 3 & 2 & 1 & 1 & 2.89 & 16.57 & 8.40 \\
 & \multirow{2}{*}{RRSI} & S01 & 6 & 2 & 3 & 0 & \multicolumn{2}{c}{$\Hbase$ reuse\resultmark{\dagger}} & \missing & 10.21 & 0.00 \\
 &  & S02 & 18 & 7 & 7 & 5 & 6 & 4 & 20.37 & 31.76 & 16.53 \\
 & \multirow{2}{*}{AFlow} & S01 & 16 & 1 & 12 & 6 & 7 & 3 & 8.82 & 14.55 & 4.31 \\
 &  & S02 & 18 & 1 & 12 & 8 & 8 & 3 & 7.71 & 13.22 & 8.23 \\
\midrule[0.35pt]
\multirow{8}{*}{\textbf{TAU}} & \multirow{2}{*}{GEPA-P} & S01 & 16 & 4 & 9 & 3 & 3 & 1 & 12.29 & 62.40 & 13.30 \\
 &  & S02 & 16 & 8 & 7 & 5 & 1 & 1 & 5.25 & 61.37 & 26.47 \\
 & \multirow{2}{*}{ACE} & S01 & 13 & 6 & 7 & 5 & 7 & 5 & 46.46 & 62.40 & 21.30 \\
 &  & S02 & 12 & 8 & 4 & 2 & 1 & 1 & 6.18 & 41.33 & 13.16 \\
 & \multirow{2}{*}{RRSI} & S01 & 8 & 3 & 4 & 2 & 1 & 1 & 7.43 & 32.90 & 8.38 \\
 &  & S02 & 33 & 9 & 20 & 11 & 8 & 4 & 53.04 & 154.94 & 51.75 \\
 & \multirow{2}{*}{HarnessMM} & S01 & 18 & 0 & 9 & 6 & 2 & 1 & 9.14 & 60.78 & 0.00 \\
 &  & S02 & 26 & 0 & 10 & 10 & 2 & 1 & 8.73 & 54.48 & 4.41 \\
\midrule[0.35pt]
\multirow{8}{*}{\textbf{APP}} & \multirow{2}{*}{GEPA-P} & S01 & 12 & 3 & 7 & 1 & 6 & 1 & 25.84 & 58.52 & 5.40 \\
 &  & S02 & 6 & 2 & 2 & 0 & \multicolumn{2}{c}{$\Hbase$ reuse\resultmark{\dagger}} & \missing & 16.58 & 0.00 \\
 & \multirow{2}{*}{ACE} & S01 & 6 & 2 & 3 & 0 & \multicolumn{2}{c}{$\Hbase$ reuse\resultmark{\dagger}} & \missing & 27.08 & 0.00 \\
 &  & S02 & 6 & 4 & 1 & 0 & \multicolumn{2}{c}{$\Hbase$ reuse\resultmark{\dagger}} & \missing & 12.95 & 0.00 \\
 & \multirow{2}{*}{RRSI} & S01 & 7 & 4 & 3 & 1 & 1 & 1 & 16.85 & 29.53 & 4.77 \\
 &  & S02 & 6 & 2 & 3 & 0 & \multicolumn{2}{c}{$\Hbase$ reuse\resultmark{\dagger}} & \missing & 23.87 & 0.00 \\
 & \multirow{2}{*}{HarnessMM} & S01 & 6 & 0 & 0 & 0 & \multicolumn{2}{c}{$\Hbase$ reuse\resultmark{\dagger}} & \missing & 50.03 & 0.00 \\
 &  & S02 & 8 & 0 & 1 & 1 & 2 & 1 & 16.20 & 48.29 & 10.03 \\
\bottomrule
\end{tabular*}
\par\vspace{3pt}
{\resultnotesize\raggedright
Expanded counts evaluations on $n+m$ tasks. The tested candidate first appeared as a nominee in round $r$. Depth counts inherited revisions.\par
$E_r$ and $E_{\rm end}$ give cumulative Evolve costs through round $r$ and the last reported round, respectively. Selection counts only new evaluations.\par
$\dagger$ marks reuse of $\Hbase$ results. Reused measurements add no tokens. \Cref{tab:searchcost} also counts extra attempts and improver calls.\par
}
\end{minipage}
\end{table}

\begin{table}[!ht]
\caption{\textcolor{black}{Candidate nominations and selection outcomes on AppWorld. All three AppWorld nominees failed Selection and were tested for diagnostic purposes. Each stage uses its paired $\Hbase$. Bold values violate the Selection thresholds ($\Delta Q\geq-200/57$ pp and $C/C_0\leq 1$).}}\label{tab:appworld-nominees}
\centering\small\setlength{\tabcolsep}{4pt}
\renewcommand{\arraystretch}{1.12}
\begin{tabular*}{\linewidth}{@{\extracolsep{\fill}}lcc*{3}{cc}@{}}
\toprule & & & \multicolumn{2}{c}{Evolve (60 tasks)} & \multicolumn{2}{c}{Selection (57 tasks)} & \multicolumn{2}{c}{Test (585 tasks)} \\
\cmidrule(lr){4-5}\cmidrule(lr){6-7}\cmidrule(l){8-9}
Method & Seed & Round & $\Delta Q$ (pp) & $C/C_0$ & $\Delta Q$ (pp) & $C/C_0$ & $\Delta Q$ (pp) & $C/C_0$ \\
\midrule
GEPA-P & S01 & 6 & \hphantom{0}$-$1.67 & 0.888 & \textbf{\hphantom{0}$-$5.26} & \textbf{1.031} & \hphantom{0}$-$2.91 & 0.915 \\
RRSI & S01 & 1 & \hphantom{0}$-$3.33 & 0.916 & \textbf{\hphantom{0}$-$8.77} & 0.910 & $-$10.43 & 0.840 \\
HarnessMM & S02 & 2 & \hphantom{0}$-$1.67 & 1.023 & \hphantom{0}$+$7.02 & \textbf{1.044} & \hphantom{0}$+$4.96 & 1.012 \\
\bottomrule
\end{tabular*}
\end{table}

\clearpage
\clearpage
\clearpage
\clearpage
\clearpage
\clearpage
\clearpage
\clearpage
\clearpage

\clearpage
\section{Paired Execution Cases}
\label{app:cases}

We paired each S02 candidate with $\Hbase$ on the same test task and execution seed (102). Within each group, we chose the pair nearest the median cost ratio, breaking ties by task ID. Both executions succeeded in groups A, C, and D. \Cref{tab:paired-calls} lists every model call.

\begin{itemize}
\item[A.] AFlow on HotpotQA used fewer tokens with the same number of calls as $\Hbase$ (at most five per execution, 338 pairs).
\item[B.] RRSI on HotpotQA used fewer tokens and calls but missed an exact match that $\Hbase$ achieved (at most eight baseline calls, 16 pairs).
\item[C.] HarnessMM on $\tau^2$-Bench used native execution (at most 30 calls across both executions, 16 pairs).
\item[D.] HarnessMM on ALFWorld generated a bank without substituting any callbacks (at most 12 calls across both executions, 250 pairs).
\end{itemize}

\paragraph{A. Lower input cost at unchanged exact match.}
The question asks, ``Are both Snowboard Magazine and The Believer sporting magazines?'' Both executions answered ``no'' correctly. Each used two reasoning calls and a final call, with 780 output tokens in total. The round-8 AFlow workflow kept only the first demonstration on each reasoning call and none on the final call. It retained all retrieved paragraphs. The entire saving came from input, which fell from 24,388 to 3,694 tokens.

\paragraph{B. Fewer calls with a loss in exact match.}
The question asks what kind of actor Katie Sagona is known as because she acted as a child. Both the reference and $\Hbase$ gave ``child actor.'' The RRSI policy from round 6 returned ``child actress.'' The wording changed EM from 1 to 0, with F1 of 0.5. RRSI made one reasoning call before answering, compared with two for $\Hbase$. Without the intermediate queries or retrieved text, we cannot tell whether the agent stopped too early.

\begin{table}[htbp]
\caption{Call-level token use in four paired test cases (S02, execution seed 102). Arrows show task scores and total token counts from $\Hbase$ to the candidate. Percentages give the change in total tokens relative to $\Hbase$.}
\label{tab:paired-calls}
\centering\small
\renewcommand{\arraystretch}{1.14}
\setlength{\tabcolsep}{5pt}
\newcommand{\caseheading}[5]{%
  \multicolumn{7}{@{}l@{}}{\makebox[0pt][l]{%
    \colorbox{resultband}{\makebox[\dimexpr\linewidth-2\fboxsep\relax][l]{%
      \strut\makebox[.305\linewidth][l]{\textbf{#1}}\textit{#2}\hfill
      #3\makebox[.23\linewidth][r]{#4 tokens}\makebox[.105\linewidth][r]{#5}}}}}}
\begin{tabular*}{\linewidth}{@{\extracolsep{\fill}}clrr@{\hspace{3em}}lrr@{}}
\toprule
\multirow{2}{*}{Call} & \multicolumn{3}{c@{\hspace{3em}}}{\textbf{Native harness} ($\Hbase$)} & \multicolumn{3}{@{}c@{}}{\textbf{Candidate}} \\
\cmidrule(l{\tabcolsep}r{3em}){2-4}\cmidrule{5-7}
 & Stage & Input & Output & Stage & Input & Output \\
\midrule
\caseheading{A. AFlow on HotpotQA}{Fewer demonstrations}{EM $1 \to 1$}{25,168 $\to$ 4,474}{$-82.22\%$} \\
\addlinespace[2pt]
1 & Reasoning & 7,831 & 229 & Reasoning & 1,114 & 268 \\
2 & Reasoning & 8,309 & 235 & Reasoning & 1,586 & 214 \\
3 & Final & 8,248 & 316 & Final & 994 & 298 \\
\cmidrule(l{\tabcolsep}r{3em}){2-4}\cmidrule{5-7}
\textbf{Total} &  & \textbf{24,388} & \textbf{780} &  & \textbf{3,694} & \textbf{780} \\
\addlinespace[5pt]
\caseheading{B. RRSI on HotpotQA}{One fewer call}{EM $1 \to 0$}{24,917 $\to$ 16,347}{$-34.39\%$} \\
\addlinespace[2pt]
1 & Reasoning & 7,914 & 210 & Reasoning & 8,094 & 175 \\
2 & Reasoning & 8,297 & 93 & Final & 7,898 & 180 \\
3 & Final & 8,214 & 189 & \missing & \missing & \missing \\
\cmidrule(l{\tabcolsep}r{3em}){2-4}\cmidrule{5-7}
\textbf{Total} &  & \textbf{24,425} & \textbf{492} &  & \textbf{15,992} & \textbf{355} \\
\addlinespace[5pt]
\caseheading{C. HarnessMM on $\tau^2$-Bench}{Native routing}{Reward $1 \to 1$}{47,700 $\to$ 47,729}{$+0.06\%$} \\
\addlinespace[2pt]
1 & Simulator & 681 & 110 & Simulator & 681 & 110 \\
2 & Agent & 5,107 & 126 & Agent & 5,107 & 157 \\
3 & Simulator & 782 & 99 & Simulator & 782 & 99 \\
4 & Agent & 5,206 & 88 & Agent & 5,206 & 88 \\
5 & Agent & 5,569 & 264 & Agent & 5,569 & 264 \\
6 & Simulator & 983 & 91 & Simulator & 983 & 91 \\
7 & Agent & 5,764 & 209 & Agent & 5,764 & 206 \\
8 & Simulator & 1,102 & 73 & Simulator & 1,102 & 72 \\
9 & Agent & 5,872 & 208 & Agent & 5,872 & 158 \\
10 & Agent & 6,308 & 83 & Agent & 6,308 & 103 \\
11 & Simulator & 1,186 & 52 & Simulator & 1,198 & 46 \\
12 & Agent & 6,391 & 50 & Agent & 6,405 & 56 \\
13 & Simulator & 1,239 & 57 & Simulator & 1,253 & 49 \\
\cmidrule(l{\tabcolsep}r{3em}){2-4}\cmidrule{5-7}
\textbf{Total} &  & \textbf{46,190} & \textbf{1,510} &  & \textbf{46,230} & \textbf{1,499} \\
\addlinespace[5pt]
\caseheading{D. HarnessMM on ALFWorld}{Empty action bank}{Success $1 \to 1$}{7,897 $\to$ 8,222}{$+4.12\%$} \\
\addlinespace[2pt]
1 & Plan & 2,432 & 1,187 & Plan & 2,560 & 1,311 \\
2 & Code check & 1,118 & 1,320 & Code check & 1,118 & 1,363 \\
3 & In-plan & 306 & 1,290 & In-plan & 306 & 1,320 \\
4 & In-plan & 136 & 108 & In-plan & 136 & 108 \\
\cmidrule(l{\tabcolsep}r{3em}){2-4}\cmidrule{5-7}
\textbf{Total} &  & \textbf{3,992} & \textbf{3,905} &  & \textbf{4,120} & \textbf{4,102} \\
\bottomrule
\end{tabular*}
\par\smallskip
{\footnotesize\raggedright
\textit{Note.} Rows follow model call order and exclude tool operations. Dashes indicate that RRSI finished after call 2 in case B.\par}
\end{table}

\paragraph{C. Native routing and tool use.}
After user confirmation, both agents updated the passenger's surname with \texttt{update\_reservation\_passengers} and earned reward 1. HarnessMM routed the task to the native actor and skipped bank generation. Each execution used 13 model calls. Total costs differed by 29 tokens.

\paragraph{D. An empty action bank.}
Both agents cleaned and placed a plate in a seen ALFWorld environment. The baseline action text is unavailable. Each execution required an initial plan, a code check, and two in-plan calls. HarnessMM generated an empty bank and replaced no calls. Its planning call cost 3,871 tokens, compared with 3,619 for $\Hbase$.

\clearpage
\section{Cost Distributions, Failure Structure, and Task Categories}
\label{app:distributions}

\subsection{Is the average saving a tail effect?}
\Cref{tab:baseline-distribution,tab:cost-distribution} report median, 95th-percentile, and maximum costs by seed. We recompute the ratio of mean costs after removing pairs above the within-seed 90th percentile of baseline cost. We also report ratios on tasks both policies solved, a supplementary comparison conditioned on both outcomes.

On HotpotQA, trimming changed AFlow's savings from 78.88\% to 79.04\% in S01 and from 80.53\% to 80.83\% in S02. On tasks both policies solved, the cost ratios were 0.198 and 0.184, respectively. On ALFWorld, ACE saved 4.73\% and 6.84\% after trimming, with ratios of 0.927 and 0.923 on jointly successful tasks.

For RRSI on ALFWorld, trimming reduced savings from 24.76\% to 21.69\% in S01 and from 20.64\% to 17.50\% in S02. Cost ratios on jointly successful tasks were 0.724 and 0.789. Despite lower median and 95th-percentile costs in both runs, the maxima rose from 30,409 to 63,980 tokens in S01 and from 44,991 to 52,003 in S02.

On HotpotQA in S02, RRSI reduced median cost from 25,551.5 to 16,910 tokens while the 95th percentile rose from 45,397.7 to 72,599.2. On AppWorld, the most expensive tenth of baseline tasks accounted for 12.69 percentage points of the diagnostic RRSI policy's 15.97\% saving in S01.

\begin{table}[!htbp]
\centering
\begin{minipage}{0.90\linewidth}
\caption{\textcolor{black}{Distribution of native harness performance across test tasks. Per-task test cost distributions for the native harness $\Hbase$ across five benchmarks, in thousands of tokens.}}
\label{tab:baseline-distribution}
\centering\small
\renewcommand{\arraystretch}{1.18}
\setlength{\tabcolsep}{16pt}
\begin{tabular*}{\linewidth}{@{\extracolsep{\fill}}l*{6}{r}@{}}
\toprule
& \multicolumn{2}{c}{Median} & \multicolumn{2}{c}{P95} & \multicolumn{2}{c@{}}{Max} \\
\cmidrule(lr){2-3}\cmidrule(lr){4-5}\cmidrule(l){6-7}
Benchmark & S01 & S02 & S01 & S02 & S01 & S02 \\
\midrule
IFBench & $2.16$ & $2.87$ & $14.99$ & $17.57$ & $32.84$ & $26.77$ \\
ALFWorld & $7.75$ & $7.71$ & $9.61$ & $9.78$ & $30.41$ & $44.99$ \\
HotpotQA & $25.61$ & $25.55$ & $45.29$ & $45.40$ & $110.08$ & $109.31$ \\
$\tau^2$-Bench & $109.22$ & $113.52$ & $381.11$ & $304.10$ & $581.13$ & $399.36$ \\
AppWorld & $160.48$ & $158.33$ & $700.24$ & $656.08$ & $928.37$ & $941.90$ \\
\bottomrule
\end{tabular*}
\par\vspace{4pt}
{\resultnotesize\raggedright P95 denotes the 95th percentile. Quantiles use linear interpolation.\par}
\end{minipage}
\end{table}

\subsection{Which outcome pairs contribute to savings?}
All observed primary scores were binary. We group tasks by which policies succeeded. For a partition $A$, its contribution to the overall saving in percentage points is
\begin{equation}
100\,\frac{\sum_{i\in A}(C_{0i}-C_i)}{\sum_i C_{0i}}.
\label{eq:outcome-contribution}
\end{equation}
These observed contributions sum to the overall saving. A negative value indicates higher cost under the candidate.

On HotpotQA in S02, AFlow saved tokens in all four groups. The 499 joint successes contributed 37.94 percentage points and the 415 joint failures contributed 35.40. The 32 tasks solved only by $\Hbase$ contributed 2.62 points and the 54 solved only by AFlow contributed 4.57. For RRSI, 503 joint successes contributed 10.59 of the 13.55 points saved. RRSI lost 28 tasks and gained 63 relative to $\Hbase$.

On AppWorld in S01, 230 joint failures contributed 13.05 of RRSI's 15.97 points saved. The 214 joint successes contributed only 1.18 points. RRSI increased costs by 1.48 points on the 101 tasks solved only by $\Hbase$ and saved 3.23 points on the 40 tasks it alone solved.

On ALFWorld, joint successes contributed 26.18 percentage points in S01 (260 tasks) and 19.47 in S02 (259 tasks). In each run, two tasks succeeded only under $\Hbase$, increasing cost by 2.58 and 1.43 points, respectively. RRSI alone solved three tasks in S01 and six in S02. Joint failures contributed only 0.85 and 0.49 points of savings.

\begin{table}[p]
\caption{\textcolor{black}{Distribution of token costs across test tasks. Costs are in thousands of tokens per task.}}
\label{tab:cost-distribution}
\centering\small
\renewcommand{\arraystretch}{0.96}
\setlength{\tabcolsep}{7pt}
\begin{tabular*}{\linewidth}{@{\extracolsep{\fill}}lcrrrcrrl@{\hspace{0.8em}}}
\toprule
& & \multicolumn{3}{c}{Task cost (k tokens)} & Cost ratio & \multicolumn{2}{c}{Token saving (\%)} & \\
\cmidrule(lr){3-5}\cmidrule(lr){6-6}\cmidrule(lr){7-8}
Method & Seed & Median & P95 & Max & $C_{11}$ & Trimmed & All & Status \\
\midrule
\rowcolor{resultband}[0pt][0pt]
\multicolumn{9}{@{}l@{}}{\strut\hspace{4pt}\textbf{IFBench}\quad($N=120$)} \\
Caveman & S01 & $3.18$ & $12.06$ & $29.8$ & $1.163$ & $-20.8$ & $-1.9$ & Static \\
 & S02 & $3.22$ & $15.92$ & $27.9$ & $0.946$ & $-17.0$ & $+2.5$ & Static \\
\addlinespace[1pt]
GEPA-P & S01 & $2.28$ & $18.11$ & $32.9$ & $0.967$ & $-15.9$ & $-3.4$ & Pass \\
 & S02 & $2.23$ & $17.64$ & $29.2$ & $0.794$ & $+9.6$ & $+11.7$ & Pass \\
\addlinespace[1pt]
ACE & S01 & $2.43$ & $18.21$ & $30.5$ & $1.001$ & $-16.0$ & $-6.7$ & Pass \\
 & S02 & $2.40$ & $17.78$ & $33.0$ & $0.801$ & $-4.1$ & $+3.9$ & Pass \\
\addlinespace[1pt]
RRSI & \textcolor{resultdiag}{S01} & \textcolor{resultdiag}{$2.97$} & \textcolor{resultdiag}{$20.00$} & \textcolor{resultdiag}{$31.5$} & \textcolor{resultdiag}{$1.167$} & \textcolor{resultdiag}{$-32.2$} & \textcolor{resultdiag}{$-21.7$} & \textcolor{resultdiag}{Diag} \\
 & S02 & $2.47$ & $16.39$ & $33.1$ & $0.741$ & $-1.4$ & $+5.6$ & Pass \\
\addlinespace[1pt]
AFlow & S01 & $1.82$ & $12.56$ & $21.8$ & $0.729$ & $+10.5$ & $+21.9$ & Pass \\
 & S02 & $2.42$ & $15.22$ & $32.9$ & $0.804$ & $-1.1$ & $+13.2$ & Pass \\
\addlinespace[2pt]
\rowcolor{resultband}[0pt][0pt]
\multicolumn{9}{@{}l@{}}{\strut\hspace{4pt}\textbf{ALFWorld}\quad($N=274$)} \\
Caveman & S01 & $11.39$ & $39.55$ & $59.4$ & $1.988$ & $-100.9$ & $-104.5$ & Static \\
 & S02 & $11.34$ & $39.02$ & $67.5$ & $1.930$ & $-100.8$ & $-99.1$ & Static \\
\addlinespace[1pt]
GEPA-P & S01 & $6.84$ & $8.87$ & $32.0$ & $0.897$ & $+9.4$ & $+10.2$ & Pass \\
 & S02 & $6.76$ & $11.58$ & $43.2$ & $0.910$ & $+7.4$ & $+9.1$ & Pass \\
\addlinespace[1pt]
ACE & S01 & $6.99$ & $9.55$ & $46.8$ & $0.927$ & $+4.7$ & $+4.3$ & Pass \\
 & S02 & $6.87$ & $9.27$ & $42.3$ & $0.923$ & $+6.8$ & $+9.3$ & Pass \\
\addlinespace[1pt]
RRSI & S01 & $5.69$ & $7.32$ & $64.0$ & $0.724$ & $+21.7$ & $+24.8$ & Pass \\
 & S02 & $6.01$ & $8.98$ & $52.0$ & $0.789$ & $+17.5$ & $+20.6$ & Pass \\
\addlinespace[1pt]
HarnessMM & S01 & $7.72$ & $9.47$ & $45.0$ & $1.019$ & $+0.2$ & $-3.3$ & Pass\smash{\resultmark{\ddagger}} \\
 & S02 & $7.94$ & $10.15$ & $28.7$ & $1.034$ & $-4.4$ & $-0.5$ & Pass \\
\addlinespace[2pt]
\rowcolor{resultband}[0pt][0pt]
\multicolumn{9}{@{}l@{}}{\strut\hspace{4pt}\textbf{HotpotQA}\quad($N=1{,}000$)} \\
Caveman & S01 & $28.81$ & $51.15$ & $122.7$ & $1.081$ & $-11.6$ & $-10.3$ & Static \\
 & S02 & $28.77$ & $59.28$ & $122.7$ & $1.079$ & $-13.2$ & $-11.1$ & Static \\
\addlinespace[1pt]
GEPA-P & S01 & $24.91$ & $99.82$ & $108.6$ & $0.835$ & $+0.6$ & $-1.5$ & Pass \\
 & S02 & $24.67$ & $99.87$ & $109.6$ & $0.859$ & $-0.8$ & $-3.8$ & Pass \\
\addlinespace[1pt]
ACE & S01 & $25.02$ & $100.55$ & $110.8$ & $0.849$ & $+0.4$ & $-1.8$ & Pass \\
 & S02 & $25.07$ & $99.16$ & $111.0$ & $0.892$ & $-1.8$ & $-3.9$ & Pass \\
\addlinespace[1pt]
RRSI & S01 & $25.61$ & $45.29$ & $110.1$ & $1.000$ & $+0.0$ & $+0.0$ & No finalist\smash{\resultmark{\dagger}} \\
 & S02 & $16.91$ & $72.60$ & $108.6$ & $0.775$ & $+15.0$ & $+13.5$ & Pass \\
\addlinespace[1pt]
AFlow & S01 & $5.35$ & $11.54$ & $33.2$ & $0.198$ & $+79.0$ & $+78.9$ & Pass \\
 & S02 & $4.77$ & $11.57$ & $29.8$ & $0.184$ & $+80.8$ & $+80.5$ & Pass \\
\addlinespace[2pt]
\rowcolor{resultband}[0pt][0pt]
\multicolumn{9}{@{}l@{}}{\strut\hspace{4pt}\textbf{$\tau^2$-Bench}\quad($N=60$)} \\
Caveman & S01 & $119.54$ & $329.35$ & $528.4$ & $0.999$ & $-10.7$ & $-3.3$ & Static \\
 & S02 & $112.86$ & $299.13$ & $422.7$ & $1.049$ & $-10.2$ & $-3.1$ & Static \\
\addlinespace[1pt]
GEPA-P & S01 & $104.97$ & $355.27$ & $568.8$ & $0.955$ & $+0.5$ & $+1.3$ & Pass \\
 & S02 & $107.64$ & $311.94$ & $469.4$ & $0.981$ & $-6.5$ & $+1.7$ & Pass \\
\addlinespace[1pt]
ACE & S01 & $102.91$ & $318.52$ & $383.3$ & $0.927$ & $-0.7$ & $+7.7$ & Pass \\
 & \textcolor{resultdiag}{S02} & \textcolor{resultdiag}{$108.85$} & \textcolor{resultdiag}{$374.71$} & \textcolor{resultdiag}{$427.5$} & \textcolor{resultdiag}{$0.995$} & \textcolor{resultdiag}{$-9.7$} & \textcolor{resultdiag}{$-2.9$} & \textcolor{resultdiag}{Diag} \\
\addlinespace[1pt]
RRSI & S01 & $93.70$ & $306.85$ & $528.4$ & $0.974$ & $+6.3$ & $+10.0$ & Pass \\
 & S02 & $111.80$ & $309.97$ & $377.9$ & $0.978$ & $-6.2$ & $+1.5$ & Pass \\
\addlinespace[1pt]
HarnessMM & S01 & $111.55$ & $313.22$ & $501.5$ & $0.918$ & $-2.8$ & $+5.3$ & Pass\smash{\resultmark{\ddagger}} \\
 & S02 & $107.44$ & $316.72$ & $483.7$ & $0.967$ & $-5.0$ & $+2.3$ & Pass\smash{\resultmark{\ddagger}} \\
\addlinespace[2pt]
\rowcolor{resultband}[0pt][0pt]
\multicolumn{9}{@{}l@{}}{\strut\hspace{4pt}\textbf{AppWorld}\quad($N=585$)} \\
Caveman & S01 & $158.79$ & $772.00$ & $1{,}137.6$ & $1.054$ & $-13.8$ & $+2.2$ & Static \\
 & S02 & $163.37$ & $798.14$ & $1{,}013.1$ & $1.042$ & $-22.5$ & $-6.5$ & Static \\
\addlinespace[1pt]
GEPA-P & \textcolor{resultdiag}{S01} & \textcolor{resultdiag}{$158.49$} & \textcolor{resultdiag}{$637.90$} & \textcolor{resultdiag}{$932.7$} & \textcolor{resultdiag}{$1.022$} & \textcolor{resultdiag}{$-3.1$} & \textcolor{resultdiag}{$+8.5$} & \textcolor{resultdiag}{Diag} \\
 & S02 & $158.33$ & $656.08$ & $941.9$ & $1.000$ & $+0.0$ & $+0.0$ & No finalist\smash{\resultmark{\dagger}} \\
\addlinespace[1pt]
ACE & S01 & $160.48$ & $700.24$ & $928.4$ & $1.000$ & $+0.0$ & $+0.0$ & No finalist\smash{\resultmark{\dagger}} \\
 & S02 & $158.33$ & $656.08$ & $941.9$ & $1.000$ & $+0.0$ & $+0.0$ & No finalist\smash{\resultmark{\dagger}} \\
\addlinespace[1pt]
RRSI & \textcolor{resultdiag}{S01} & \textcolor{resultdiag}{$140.31$} & \textcolor{resultdiag}{$652.17$} & \textcolor{resultdiag}{$900.3$} & \textcolor{resultdiag}{$0.944$} & \textcolor{resultdiag}{$+4.9$} & \textcolor{resultdiag}{$+16.0$} & \textcolor{resultdiag}{Diag} \\
 & S02 & $158.33$ & $656.08$ & $941.9$ & $1.000$ & $+0.0$ & $+0.0$ & No finalist\smash{\resultmark{\dagger}} \\
\addlinespace[1pt]
HarnessMM & S01 & $160.48$ & $700.24$ & $928.4$ & $1.000$ & $+0.0$ & $+0.0$ & No finalist\smash{\resultmark{\dagger}} \\
 & \textcolor{resultdiag}{S02} & \textcolor{resultdiag}{$159.02$} & \textcolor{resultdiag}{$663.13$} & \textcolor{resultdiag}{$930.2$} & \textcolor{resultdiag}{$0.985$} & \textcolor{resultdiag}{$-16.8$} & \textcolor{resultdiag}{$-1.2$} & \textcolor{resultdiag}{Diag} \\
\bottomrule
\end{tabular*}
\par\vspace{4pt}
{\resultnotesize\raggedright
$C_{11}$ is the ratio of total tokens (candidate/$\Hbase$) on tasks both solved. \emph{Trimmed} excludes pairs above the within-seed 90th percentile of $\Hbase$ cost.\par
\emph{All} includes every pair. Positive savings mean fewer tokens than $\Hbase$. As in \cref{tab:perseed}, Static denotes the fixed control and Pass a qualifying policy.\par
\resultlegend{Diag}\par}
\end{table}
\clearpage

\subsection{Quality and cost by task category}
\Cref{tab:task-categories} reports post hoc comparisons by seed, without adjustment for multiple testing.

{\renewcommand{\arraystretch}{0.85}\begin{table}[!htbp]
\caption{Quality changes and token savings relative to $\Hbase$ by task category and seed.}
\label{tab:task-categories}
\centering\small
\renewcommand{\arraystretch}{1.12}
\setlength{\tabcolsep}{14pt}
\begin{tabular*}{\linewidth}{@{\extracolsep{\fill}}llrrrrr@{}}
\toprule
& & & \multicolumn{2}{c}{Quality change (pp)} & \multicolumn{2}{c@{}}{Token saving (\%)} \\
\cmidrule(lr){4-5}\cmidrule(l){6-7}
Method & Task category & $n$ & S01 & S02 & S01 & S02 \\
\midrule
\rowcolor{resultband}[0pt][0pt]
\multicolumn{7}{@{}l@{}}{\strut\hspace{4pt}\textbf{IFBench}\quad($N=120$)} \\
AFlow & Count & 23 & $-21.7$ & $-4.3$ & $+13.5$ & $+20.7$ \\
 & Format & 41 & $-4.9$ & $+2.4$ & $+18.6$ & $+2.6$ \\
 & Ratio & 18 & $-5.6$ & $-22.2$ & $-12.6$ & $+27.1$ \\
 & Words & 31 & $+19.4$ & $+3.2$ & $+30.0$ & $+1.9$ \\
 & Sentence & 10 & $-20.0$ & $-20.0$ & $+34.4$ & $+25.8$ \\
\addlinespace[3pt]
\rowcolor{resultband}[0pt][0pt]
\multicolumn{7}{@{}l@{}}{\strut\hspace{4pt}\textbf{ALFWorld}\quad($N=274$)} \\
ACE & Examine under light & 31 & $-3.2$ & $+6.5$ & $-1.6$ & $+19.5$ \\
 & Simple placement & 59 & $+0.0$ & $+0.0$ & $+8.5$ & $+7.8$ \\
 & Clean and place & 58 & $-3.4$ & $-1.7$ & $+2.8$ & $+10.6$ \\
 & Cool and place & 46 & $+0.0$ & $+0.0$ & $+10.2$ & $+9.4$ \\
 & Heat and place & 39 & $+2.6$ & $-2.6$ & $+10.1$ & $+10.8$ \\
 & Two-object placement & 41 & $-2.4$ & $+0.0$ & $-3.8$ & $-1.1$ \\
\addlinespace[3pt]
RRSI & Examine under light & 31 & $+3.2$ & $-3.2$ & $+30.2$ & $+7.7$ \\
 & Simple placement & 59 & $-1.7$ & $+0.0$ & $+10.3$ & $+21.2$ \\
 & Clean and place & 58 & $+1.7$ & $+3.4$ & $+27.4$ & $+33.5$ \\
 & Cool and place & 46 & $+0.0$ & $+4.3$ & $+26.9$ & $+23.5$ \\
 & Heat and place & 39 & $+2.6$ & $+0.0$ & $+28.6$ & $+23.3$ \\
 & Two-object placement & 41 & $-2.4$ & $+2.4$ & $+27.4$ & $+10.2$ \\
\addlinespace[3pt]
\rowcolor{resultband}[0pt][0pt]
\multicolumn{7}{@{}l@{}}{\strut\hspace{4pt}\textbf{HotpotQA}\quad($N=1{,}000$)} \\
AFlow & Bridge & 799 & $+0.3$ & $+2.8$ & $+78.7$ & $+80.3$ \\
 & Comparison & 201 & $-3.0$ & $+0.0$ & $+79.7$ & $+81.4$ \\
\addlinespace[3pt]
RRSI & Bridge & 799 & \resultdash & $+4.1$ & \resultdash & $+12.1$ \\
 & Comparison & 201 & \resultdash & $+1.0$ & \resultdash & $+19.5$ \\
\addlinespace[3pt]
\rowcolor{resultband}[0pt][0pt]
\multicolumn{7}{@{}l@{}}{\strut\hspace{4pt}\textbf{$\tau^2$-Bench}\quad($N=60$)} \\
GEPA-P & Airline & 20 & $-5.0$ & $+0.0$ & $+1.6$ & $+5.1$ \\
 & Retail & 20 & $+5.0$ & $-5.0$ & $-1.0$ & $-4.1$ \\
 & Telecom & 20 & $-20.0$ & $+25.0$ & $+2.1$ & $+3.2$ \\
\addlinespace[3pt]
\rowcolor{resultband}[0pt][0pt]
\multicolumn{7}{@{}l@{}}{\strut\hspace{4pt}\textbf{AppWorld}\quad($N=585$)} \\
RRSI & Difficulty 1 & 129 & \textcolor{resultdiag}{$-7.0$} & \resultdash & \textcolor{resultdiag}{$+13.2$} & \resultdash \\
 & Difficulty 2 & 198 & \textcolor{resultdiag}{$-9.6$} & \resultdash & \textcolor{resultdiag}{$+16.8$} & \resultdash \\
 & Difficulty 3 & 258 & \textcolor{resultdiag}{$-12.8$} & \resultdash & \textcolor{resultdiag}{$+16.0$} & \resultdash \\
\bottomrule
\end{tabular*}
\par\vspace{4pt}
{\resultnotesize\raggedright
$N$ is the test set size and $n$ the number of tasks in each category. Only IFBench families with at least ten tasks are shown.\par
IFBench families may overlap. Categories within each other benchmark are disjoint. A dash means no breakdown is shown for that seed.\par
\textcolor{resultdiag}{Gray values} mark the diagnostic RRSI test on AppWorld (S01). All other policies shown passed Selection.\par}
\end{table}
}

AFlow saved tokens on both types of HotpotQA questions. In S01, exact match fell by 2.99 pp on the 201 comparison questions and rose by 0.25 pp on bridge questions. On IFBench, AFlow saved tokens but lost 20 pp in strict accuracy on sentence constraints in both runs. This family contains ten tasks and may overlap with other families.

On $\tau^2$-Bench, the change in GEPA-P's score on telecom tasks reversed from $-20$ pp to $+25$ pp, accounting for much of the difference between runs. On AppWorld in S01, RRSI lost quality at all three difficulty levels.

On ALFWorld, ACE spent more tokens on two-object placement in both runs despite lower costs overall. RRSI reduced mean cost in all six categories in both runs, with savings from 7.70\% to 33.50\%. It lost one task each in simple and two-object placement in S01 and one of the 31 examination tasks in S02.

\section{Candidates Selected for Testing and Key Ancestors}
\label{app:candidate-index}
Each candidate is identified by benchmark, method, seed, and first nomination round. The accompanying data record the parent links of all 269 nominees.

\begin{table}[!htbp]
\centering
\begin{minipage}{1\linewidth}
\captionsetup{justification=raggedright,singlelinecheck=false}
\caption{\textcolor{black}{Index of selected candidates and their ancestors.}}
\label{tab:candidate-index}
\centering\small
\renewcommand{\arraystretch}{1.19}
\setlength{\tabcolsep}{2.6pt}
\begin{minipage}[t]{0.48\linewidth}\vspace{0pt}
\begin{tabular*}{\linewidth}{@{\extracolsep{\fill}}lcr!{\hspace{3pt}}rrc@{}}
\toprule
Method & Seed & Round & \makebox[3em][r]{Parent} & Depth & Selection \\
\midrule
\rowcolor{resultband}[0pt][0pt]
\multicolumn{6}{@{}l@{}}{\rlap{\makebox[\linewidth][s]{\strut\hspace{3pt}\textbf{IFBench}\hfill{\resultnotesize 8 tested $\cdot$ 0 ancestors}\hspace{3pt}}}} \\
\multirow[t]{2}{*}{GEPA-P} & \multirow[t]{1}{*}{S01} & 3\rlap{\kern0.1em\raisebox{0.5ex}{\footnotesize$\star$}} & $\Hbase$ & 1 & Pass \\
 & \multirow[t]{1}{*}{S02} & 8\rlap{\kern0.1em\raisebox{0.5ex}{\footnotesize$\star$}} & 5 & 2 & Pass \\
\addlinespace[3pt]
\multirow[t]{2}{*}{ACE} & \multirow[t]{1}{*}{S01} & 8\rlap{\kern0.1em\raisebox{0.5ex}{\footnotesize$\star$}} & 5 & 3 & Pass \\
 & \multirow[t]{1}{*}{S02} & 3\rlap{\kern0.1em\raisebox{0.5ex}{\footnotesize$\star$}} & $\Hbase$ & 1 & Pass \\
\addlinespace[3pt]
\multirow[t]{2}{*}{RRSI} & \multirow[t]{1}{*}{S01} & 3\rlap{\kern0.1em\raisebox{0.5ex}{\footnotesize$\star$}} & 2 & 2 & \textcolor{resultdiag}{Fail} \\
 & \multirow[t]{1}{*}{S02} & 3\rlap{\kern0.1em\raisebox{0.5ex}{\footnotesize$\star$}} & $\Hbase$ & 1 & Pass \\
\addlinespace[3pt]
\multirow[t]{2}{*}{AFlow} & \multirow[t]{1}{*}{S01} & 4\rlap{\kern0.1em\raisebox{0.5ex}{\footnotesize$\star$}} & 2 & 2 & Pass \\
 & \multirow[t]{1}{*}{S02} & 6\rlap{\kern0.1em\raisebox{0.5ex}{\footnotesize$\star$}} & 3 & 2 & Pass \\
\addlinespace[6pt]
\rowcolor{resultband}[0pt][0pt]
\multicolumn{6}{@{}l@{}}{\rlap{\makebox[\linewidth][s]{\strut\hspace{3pt}\textbf{ALFWorld}\hfill{\resultnotesize 8 tested $\cdot$ 10 ancestors}\hspace{3pt}}}} \\
\multirow[t]{2}{*}{GEPA-P} & \multirow[t]{1}{*}{S01} & 12\rlap{\kern0.1em\raisebox{0.5ex}{\footnotesize$\star$}} & 5 & 2 & Pass \\
 & \multirow[t]{1}{*}{S02} & 44\rlap{\kern0.1em\raisebox{0.5ex}{\footnotesize$\star$}} & 31 & 3 & Pass \\
\addlinespace[3pt]
\multirow[t]{2}{*}{ACE} & \multirow[t]{1}{*}{S01} & 13\rlap{\kern0.1em\raisebox{0.5ex}{\footnotesize$\star$}} & 12 & 10 & Pass \\
 & \multirow[t]{1}{*}{S02} & 21\rlap{\kern0.1em\raisebox{0.5ex}{\footnotesize$\star$}} & 20 & 11 & Pass \\
\addlinespace[3pt]
\multirow[t]{12}{*}{RRSI} & \multirow[t]{6}{*}{S01} & 2 & $\Hbase$ & 1 & Pass \\
 &  & 3 & 2 & 2 & Pass \\
 &  & 12 & 11 & 10 & Pass \\
 &  & 39 & 33 & 19 & Fail \\
 &  & 54 & 51 & 23 & Fail \\
 &  & 57\rlap{\kern0.1em\raisebox{0.5ex}{\footnotesize$\star$}} & 54 & 24 & Pass \\
\addlinespace[2pt]
 & \multirow[t]{6}{*}{S02} & 1 & $\Hbase$ & 1 & Pass \\
 &  & 3 & 1 & 2 & Pass \\
 &  & 20 & 15 & 10 & Pass \\
 &  & 35 & 33 & 22 & Pass \\
 &  & 41 & 38 & 25 & Pass \\
 &  & 43\rlap{\kern0.1em\raisebox{0.5ex}{\footnotesize$\star$}} & 41 & 26 & Pass \\
\addlinespace[3pt]
\multirow[t]{2}{*}{HarnessMM} & \multirow[t]{1}{*}{S01} & 2\rlap{\kern0.1em\raisebox{0.5ex}{\footnotesize$\star$}} & $\Hbase$ & 1 & Pass \\
 & \multirow[t]{1}{*}{S02} & 1\rlap{\kern0.1em\raisebox{0.5ex}{\footnotesize$\star$}} & $\Hbase$ & 1 & Pass \\
\bottomrule
\end{tabular*}
\end{minipage}\hfill%
\begin{minipage}[t]{0.48\linewidth}\vspace{0pt}
\begin{tabular*}{\linewidth}{@{\extracolsep{\fill}}lcr!{\hspace{3pt}}rrc@{}}
\toprule
Method & Seed & Round & \makebox[3em][r]{Parent} & Depth & Selection \\
\midrule
\rowcolor{resultband}[0pt][0pt]
\multicolumn{6}{@{}l@{}}{\rlap{\makebox[\linewidth][s]{\strut\hspace{3pt}\textbf{HotpotQA}\hfill{\resultnotesize 7 tested $\cdot$ 7 ancestors}\hspace{3pt}}}} \\
\multirow[t]{2}{*}{GEPA-P} & \multirow[t]{1}{*}{S01} & 15\rlap{\kern0.1em\raisebox{0.5ex}{\footnotesize$\star$}} & 6 & 2 & Pass \\
 & \multirow[t]{1}{*}{S02} & 1\rlap{\kern0.1em\raisebox{0.5ex}{\footnotesize$\star$}} & $\Hbase$ & 1 & Pass \\
\addlinespace[2pt]
\multirow[t]{2}{*}{ACE} & \multirow[t]{1}{*}{S01} & 7\rlap{\kern0.1em\raisebox{0.5ex}{\footnotesize$\star$}} & 6 & 3 & Pass \\
 & \multirow[t]{1}{*}{S02} & 1\rlap{\kern0.1em\raisebox{0.5ex}{\footnotesize$\star$}} & $\Hbase$ & 1 & Pass \\
\addlinespace[2pt]
\multirow[t]{4}{*}{RRSI} & \multirow[t]{4}{*}{S02} & 1 & $\Hbase$ & 1 & Pass \\
 &  & 3 & 1 & 2 & Pass \\
 &  & 4 & 3 & 3 & Pass \\
 &  & 6\rlap{\kern0.1em\raisebox{0.5ex}{\footnotesize$\star$}} & 4 & 4 & Pass \\
\addlinespace[2pt]
\multirow[t]{6}{*}{AFlow} & \multirow[t]{3}{*}{S01} & 1 & Native & 1 & Fail \\
 &  & 5 & 1 & 2 & Pass \\
 &  & 7\rlap{\kern0.1em\raisebox{0.5ex}{\footnotesize$\star$}} & 5 & 3 & Pass \\
\addlinespace[2pt]
 & \multirow[t]{3}{*}{S02} & 4 & Native & 1 & Fail \\
 &  & 7 & 4 & 2 & Pass \\
 &  & 8\rlap{\kern0.1em\raisebox{0.5ex}{\footnotesize$\star$}} & 7 & 3 & Pass \\
\addlinespace[4pt]
\rowcolor{resultband}[0pt][0pt]
\multicolumn{6}{@{}l@{}}{\rlap{\makebox[\linewidth][s]{\strut\hspace{3pt}\textbf{$\tau^2$-Bench}\hfill{\resultnotesize 8 tested $\cdot$ 0 ancestors}\hspace{3pt}}}} \\
\multirow[t]{2}{*}{GEPA-P} & \multirow[t]{1}{*}{S01} & 3\rlap{\kern0.1em\raisebox{0.5ex}{\footnotesize$\star$}} & $\Hbase$ & 1 & Pass \\
 & \multirow[t]{1}{*}{S02} & 1\rlap{\kern0.1em\raisebox{0.5ex}{\footnotesize$\star$}} & $\Hbase$ & 1 & Pass \\
\addlinespace[2pt]
\multirow[t]{2}{*}{ACE} & \multirow[t]{1}{*}{S01} & 7\rlap{\kern0.1em\raisebox{0.5ex}{\footnotesize$\star$}} & 6 & 5 & Pass \\
 & \multirow[t]{1}{*}{S02} & 1\rlap{\kern0.1em\raisebox{0.5ex}{\footnotesize$\star$}} & $\Hbase$ & 1 & \textcolor{resultdiag}{Fail} \\
\addlinespace[2pt]
\multirow[t]{2}{*}{RRSI} & \multirow[t]{1}{*}{S01} & 1\rlap{\kern0.1em\raisebox{0.5ex}{\footnotesize$\star$}} & $\Hbase$ & 1 & Pass \\
 & \multirow[t]{1}{*}{S02} & 8\rlap{\kern0.1em\raisebox{0.5ex}{\footnotesize$\star$}} & 6 & 4 & Pass \\
\addlinespace[2pt]
\multirow[t]{2}{*}{HarnessMM} & \multirow[t]{1}{*}{S01} & 2\rlap{\kern0.1em\raisebox{0.5ex}{\footnotesize$\star$}} & $\Hbase$ & 1 & Pass \\
 & \multirow[t]{1}{*}{S02} & 2\rlap{\kern0.1em\raisebox{0.5ex}{\footnotesize$\star$}} & $\Hbase$ & 1 & Pass \\
\addlinespace[4pt]
\rowcolor{resultband}[0pt][0pt]
\multicolumn{6}{@{}l@{}}{\rlap{\makebox[\linewidth][s]{\strut\hspace{3pt}\textbf{AppWorld}\hfill{\resultnotesize 3 tested $\cdot$ 0 ancestors}\hspace{3pt}}}} \\
\multirow[t]{1}{*}{GEPA-P} & \multirow[t]{1}{*}{S01} & 6\rlap{\kern0.1em\raisebox{0.5ex}{\footnotesize$\star$}} & $\Hbase$ & 1 & \textcolor{resultdiag}{Fail} \\
\addlinespace[2pt]
\multirow[t]{1}{*}{RRSI} & \multirow[t]{1}{*}{S01} & 1\rlap{\kern0.1em\raisebox{0.5ex}{\footnotesize$\star$}} & $\Hbase$ & 1 & \textcolor{resultdiag}{Fail} \\
\addlinespace[2pt]
\multirow[t]{1}{*}{HarnessMM} & \multirow[t]{1}{*}{S02} & 2\rlap{\kern0.1em\raisebox{0.5ex}{\footnotesize$\star$}} & $\Hbase$ & 1 & \textcolor{resultdiag}{Fail} \\
\bottomrule
\end{tabular*}
\end{minipage}
\par\vspace{3pt}
{\resultnotesize\raggedright
$\star$ marks a candidate selected for testing. Pass and Fail refer to Selection. A gray \textcolor{resultdiag}{Fail} marks a candidate tested for diagnostic purposes.\par
Parent gives the direct parent's first nomination round. Native denotes the original AFlow workflow. \Cref{tab:search-milestones} lists runs that reused $\Hbase$.\par
}
\end{minipage}
\end{table}

\end{document}